\documentclass[conference,compsoc]{IEEEtran}
\usepackage[nocompress]{cite}
\usepackage{amsmath,amssymb,amsthm}
\usepackage{graphicx}
\usepackage{booktabs}
\usepackage{multirow}
\usepackage{xcolor}
\usepackage{xspace}
\usepackage{url}
\usepackage[normalem]{ulem}
\usepackage{hyperref}
\usepackage{macros}
\hypersetup{colorlinks=true, linkcolor=claudeorange, citecolor=black, urlcolor=black, filecolor=black}
\begin{document}

\title{Beyond Loop Escape: Recurrent Horizon Truncation and the\\ Limits of Feature Hijacking in LLM Weight-Space Editing}

\def\IEEEtitletopspaceextra{-1\baselineskip}
\author{\IEEEauthorblockN{Seungki Hong\qquad Taekwang Jang}
\IEEEauthorblockA{\upshape ETH AI Center, ETH Zurich}}

\maketitle

\begin{abstract}
Language-model agents can now edit the weights of another network directly, without an optimizer. On a small reasoning
model, such edits end or prevent many of the repetition loops that run its thinking to the token limit, and they raise
its benchmark accuracy. A benchmark gain, however, does not show what an edit changed: forcing runs that reach the
token limit to answer raises accuracy by itself, so an edit that merely ends loops can score well. We therefore ask
what each edit changes, and whether its gain survives forced termination and transfers to other models. To answer, we
run tests whose predictions we registered in advance: random and matched control edits, a verbatim-copying probe,
forced termination of each edit and its base, and evaluation on held-out problems and other models. The edits fall
into two classes. Escape edits hijack a late MLP neuron that detects repetition, and random writes to it also end
loops. Because the neuron cannot tell a loop from legitimate copying, an escape edit halves verbatim copying; its
benefit also did not transfer to the other models we tested. A prevention edit instead changes four scalars: it
truncates the decay horizon of four recurrent Gated DeltaNet heads. A rule that selects such heads from the base model
alone raises MATH-500 accuracy by about 14 points in \mbox{2B-}, 4B- and 9B-parameter models of the same family, more than
matched or random heads, and also gains on held-out OlympiadBench, without reducing copying. Under forced termination,
however, this gain stays detectable in only one of the four settings we tested. A theoretical account bounds what any
edit that acts only on loops can gain. Edits that fix the same symptom can thus differ in mechanism, cost and
transfer; telling them apart requires interventions, not scores.

Code, analysis outputs and proofs: {\hypersetup{urlcolor=claudeorange}\url{https://github.com/skethz/beyond-loop-escape}}.
\end{abstract}

\IEEEpeerreviewmaketitle

\section{Introduction}\label{sec:intro}
\begin{figure}[t]
\centering
\includegraphics[width=\columnwidth]{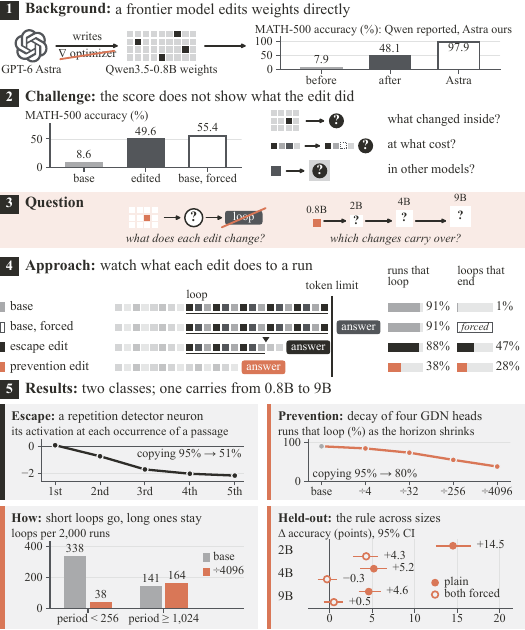}
\caption{The paper at a glance; pictograms and token strips are schematic.
\textbf{1}~Qwen: author-reported~\cite{takehi2026sparks}. Astra: GPT-6 Astra answering MATH-500 itself, our
measurement (2{,}000 answers, its own decoding). \textbf{2}~MATH-500, frozen protocol (2{,}000 samples):
base, the 50-pass edit of~\cite{takehi2026sparks} in our evaluation, and the base under forced termination (\xref{\S}{sec:setup}).
\textbf{4}~Development set, 0.8B: runs that form a loop and looped runs that finish, for the base, the forced base, the escape edit and the prevention edit (\xref{\S}{sec:escape:sites}). \textbf{5}~Escape: activation of layer-19
neuron 11 at successive occurrences of a random 32-token block (first point $+0.08$;
\xref{\S}{sec:escape:detector}). Prevention: loop share on the development set against the horizon dose
(\xref{\S}{sec:horizon:origin}). Copying: exact copying on 144 synthetic items (\xref{\S}{sec:escape:tax}). How: loops
by period in 2{,}000 2B MATH-500 runs, base against the prevention edit moved to 2B (\xref{\S}{sec:mechanism:period}). Held-out:
OlympiadBench (frozen protocol), change in accuracy of the base-only rule, plain and with forced termination applied to both, 95\% problem-bootstrap CIs (\xref{Table~}{tab:heldout}; 9B uses the 4B head indices).}
\label{fig:teaser}
\end{figure}
\paragraph{Background}
\uline{Language-model agents can now change another network by writing its weights.} In \emph{weight-space programming}, an
agent inspects tensors and activations of a target model through a Python kernel and edits them directly, with no
optimizer and no gradient~\cite{takehi2026sparks}. The flagship example targets Qwen3.5-0.8B~\cite{qwen2026qwen35}, a small
hybrid reasoning model that interleaves recurrent Gated DeltaNet layers~\cite{yang2025gated} with softmax attention
(\xref{\S}{sec:background}) and whose thinking often repeats itself until the token limit. The authors report that a 50-pass edit raised its
MATH-500 accuracy from 7.9\% to 48.1\% and cut the share of runs that hit the limit from 93.0\% to 33.1\%. Follow-up
work finds large gains from single-column edits, but also edits whose development gains vanish on held-out data, and notes that \uline{the mechanisms behind successful edits remain unclear}~\cite{hu2026exploring}.

\paragraph{Challenge}
An agent-written edit is an opaque change to a model that others may deploy, reuse or build on. Whoever receives one must judge two things that a benchmark gain does not show: \emph{availability}, whether the model keeps returning answers within its token budget, and \emph{integrity}, whether its behaviour outside the benchmark is unchanged. The gain also does not say what changed inside the model, or whether the same change would help a different
model. These questions are hard to answer for four reasons. First, \uline{accuracy does not identify a mechanism}. Forcing runs that reach the token limit to answer already raises the 0.8B model's MATH-500 accuracy from 8.6\% to 55.4\%, so any
edit that merely ends loops can score well. Second, \uline{the coordinates of a sparse edit do not explain it}: an edit may
work because of where it writes rather than what it writes. Third, \uline{the editor's own account of an edit is a
hypothesis}, and repeated runs of one editor are not independent of each other. Fourth, \uline{transfer cannot be tested by
copying coordinates}, because a larger model need not contain counterparts of the edited sites.

\begin{highlightbox}
\paragraph{Research question}
We ask two questions about the loop edits: \emph{what computation does each edit change, and which of these
changes carry over to other models?}
\end{highlightbox}

\paragraph{Approach}
We study the edits released by Takehi et al.~\cite{takehi2026sparks}, run the same editor again to obtain further edits, and test hypotheses about them with
\uline{controlled interventions}. We \uline{compare every
edit with forced termination}; we \uline{write random directions at the same sites and truncate matched control heads}; we
\uline{treat each explanation as a prediction to test and check the main results on a held-out benchmark}; and we
\uline{derive a rule that selects heads from the base model alone}, so that transfer does not depend on counterparts. Our tests span Qwen3.5 at
0.8B, 2B, 4B and 9B parameters and Gemma~3; limit tests add five models (\xref{\S}{sec:escape:transfer}). 

\paragraph{Results and contributions}
The clearest edits fall into two classes with different mechanisms and opposite transfer (\xref{Figure~}{fig:teaser}). We make six contributions:
\begin{itemize}[\setlength{\topsep}{0pt}]
\item \textbf{Escape edits hijack a repetition detector} (\xref{\S}{sec:escape}). Two runs of one editor rewrite one
late MLP neuron that tracks how long the current text repeats earlier text. Random directions written into it also end
loops, and one of the two edits halves verbatim copying, an integrity cost that the score hides. The released 50-pass edit~\cite{takehi2026sparks} ends loops at another site, where the direction
matters.
\item \textbf{The limits of feature hijacking} (\xref{\S}{sec:escape:transfer}). The escape benefit did not transfer to the homologs we tested; a 9B detector write gains under a third of what forcing gives. A headroom bound shows where escape can pay.
\item \textbf{A prevention edit truncates a recurrent horizon} (\xref{\S}{sec:horizon}). Another run changes four
scalars, the decay parameters of four Gated DeltaNet heads. It mainly prevents loops rather than ending them, and its head
indices transfer to 2B.
\item \textbf{A four-scalar rule from the base model alone} (\xref{\S}{sec:horizon:rule}, \xref{\S}{sec:heldout}).
A rule selects four heads without an editor and raises MATH-500 accuracy by about 14 points at 2B, 4B and 9B (4B and 9B greedy), more than matched or random heads, and by 29 points at 0.8B, and gains 4.6 to 14.5 points on held-out OlympiadBench (frozen protocol; 9B: the 4B heads). Under forcing its gain stays detectable at 0.8B and, at 2B, on held-out problems only, not at 4B or 9B; at equal token cost it still beats earlier forcing at 0.8B, 2B and frozen-protocol held-out 9B.
\item \textbf{How truncation works} (\xref{\S}{sec:mechanism}). At 2B to 9B truncation removes short-period MATH-500 loops; long ones persist. At 2B, removing rule-selected attention heads cuts about as many loops as the rule but gains 12 points less.
\item \textbf{A theoretical account} (\xref{\S}{sec:background}, \xref{Appendix~}{app:formal}). We characterise the
decay edit exactly and bound what any edit that acts only on loops can gain, with machine-checked proofs in Lean~4
and Rocq.
\end{itemize}

\section{Background}\label{sec:background}

\subsection{Weight-space programming}
Takehi et al.~\cite{takehi2026sparks} let a language-model agent edit the weights of another network directly. The
agent receives a Python kernel with the target model loaded, a budget of forward passes and a task description. It may
read any tensor and run the model, but it has no optimizer and no gradient access. In their Experiment~8 an agent
(reported as GPT-6 Astra) edited Qwen3.5-0.8B, a small hybrid reasoning model whose thinking traces often repeat until
the token limit. The authors report that the edit raised MATH-500 accuracy from 7.9\% to 48.1\% and lowered the share
of traces that hit the token cap from 93.0\% to 33.1\%. They read this as removing an obstacle that kept the model from
finishing answers it could already produce. These numbers are author-reported; \xref{\S}{sec:setup} separates them from
our own evaluation of their edit and from edits that we or fresh agents found independently. We call any such
optimizer-free change of weights a \emph{weight-space edit} (\wsp edit).

\subsection{Hybrid recurrent language models}
Qwen3.5~\cite{qwen2026qwen35} interleaves Gated DeltaNet (\gdn) layers~\cite{yang2025gated} with full softmax
attention in a 3:1 pattern. The 0.8B and 2B models have 24 layers (18 \gdn layers of 16 heads, 288 \gdn heads in
total; 6 attention layers of 8 query heads). The 4B and 9B models have 32 layers (24 \gdn layers of 32 value heads, 768
\gdn heads; 8 attention layers of 16 query heads). A \gdn head keeps a matrix state $S_t$ and updates it with the gated
delta rule
\begin{equation}
  S_t = \alpha_t\, S_{t-1}(I - \beta_t k_t k_t^{\top}) + \beta_t v_t k_t^{\top}, \qquad o_t = S_t q_t,
  \label{eq:gdn}
\end{equation}
where $\beta_t\in(0,1)$ is a write strength, $\alpha_t\in(0,1)$ a decay, $v_t$ a value, $k_t$ a unit vector and $q_t$ a unit vector scaled by $d_k^{-1/2}$ (Qwen3.5 normalises both). In Qwen3.5 the decay is
\begin{equation}
  \alpha_t = \exp(g_t), \qquad g_t = -\exp(A_{\log})\,\operatorname{softplus}(a_t + b_{\mathrm{dt}}),
  \label{eq:decay}
\end{equation}
with $a_t$ a linear function of the input, one learned scalar \alog (stored as \texttt{A\_log})
and one bias $b_{\mathrm{dt}}$ per head. We define the \emph{horizon} of a head as the $e$-folding time of its decay
gate at zero input, $\tau = 1/(\exp(\alog)\operatorname{softplus}(b_{\mathrm{dt}}))$: over $\tau$ tokens the decay
factors multiply to $1/e$. The horizon describes how fast stored content fades when nothing rewrites it. A key that is presented again is
also partly overwritten by the delta term, and is kept with factor $\alpha_t(1-\beta_t)$. Adding $\ln c$ to \alog multiplies
every $g_t$ by $c$, so $\alpha_t \mapsto \alpha_t^{c}$ and the gate's $e$-folding time is divided by $c$ for every
input, while the write term $\beta_t v_t k_t^\top$ is unchanged. The edit thus speeds up fading only: $\alpha_t(1-\beta_t)$ becomes
$\alpha_t^{c}(1-\beta_t)$, not $(\alpha_t(1-\beta_t))^{c}$. This is exact in real arithmetic (\xref{Theorems~}{thm:edit} and~\ref{thm:rho}); Qwen3.5 stores
\alog in float32. Mamba2 layers~\cite{dao2024transformers}, used by Nemotron-H~\cite{nvidia2025nemotronh}, share it ($A=-\exp(\alog)$, decay $\exp(\Delta_t A)$); pure attention (Qwen3~\cite{qwen2025qwen3}) has none.

\keybox[Takeaway]{\textbf{One scalar sets a head's decay timescale.} Adding $\ln c$ to \alog divides the timescale of the decay
gate by exactly {\boldmath$c$} for every input and leaves the write term unchanged (\xref{Theorem~}{thm:edit}). Mamba2
heads share this parameter; pure-attention models have none.}

\subsection{Reasoning loops}\label{sec:loops}
Language models can fall into verbatim repetition~\cite{holtzman2020curious,xu2022learning}. In a reasoning model the
loop sits inside the thinking segment and can run until the generation limit, never closing the thinking (only 1.3\% of looped 0.8B samples finish on our development set).
We detect loops from the token ids generated so far (\xref{Figure~}{fig:measure}a). Every 32 tokens, the last 64 tokens count as a
loop if the same 64-token window already started at least twice earlier; overlapping occurrences count. Under five other settings (windows of 32 to 128 tokens, second or third occurrence) the order of the two classes in loops removed holds; the class thresholds of \xref{\S}{sec:escape:sites} hold under two of the six and the period result (\xref{\S}{sec:mechanism:period}) under four.
Only tokens before the end-of-thinking marker are scanned. The \emph{loop share} $L$ of a condition is the fraction of
generations with a detection, and the \emph{onset} $t^\ast$ of a looped generation is its first detection. The
\emph{period} of a loop is the smallest shift under which the detected window repeats. Repetition that the task asks
for, such as copying a list or a long number, is legitimate copying. Many detected loops run to the token limit, others end; we report both.

\section{Methodology}\label{sec:setup}

\paragraph{Edits and their provenance}
We keep four kinds of evidence apart. \emph{Author-reported} numbers come from the original release. For the edits
released by Takehi et al.~\cite{takehi2026sparks} we apply each to the base model and evaluate it ourselves. We also
ran their editor again ourselves (GPT-6 Astra at maximum effort, the original prompts and tool restrictions) and
obtained new edits. These are independent discoveries by that editor, but repeated runs of one editor are not independent of each
other. Finally, \emph{constructed} edits are ours: dose and scale series, random directions, transfers and the base-only rule.
\xref{Table~}{tab:edits} names the edits and model sites we refer to by name; from here on we use these names. \eGLM{} comes from a run of ours with a different editor (GLM-4.7) and
falls in neither class. Our Astra runs used two precisions for the editor's
observation arrays (float32 and the model's stored precision, the \emph{source} precision). On MATH-500 under the frozen protocol, \ePubC{}
reaches 49.6\% in our evaluation (48.1\% author-reported) and \eHorizon{}, from our 50-pass source-precision run, 49.7\% (base 8.6\%).

\begin{table}[t]
\caption{Names used in this paper. In parentheses: the editor (GPT-6 Astra or GLM-4.7) and who ran it, Takehi et
al.~\cite{takehi2026sparks} (their released 10-, 25- and 50-pass edits, evaluated by us) or us. Runs that loop, and loops that end (looped runs that still finish): change from the base
model in percentage points (development set; \xref{Section~}{sec:escape:sites}). Class: \emph{prevention} edits mainly make fewer runs loop; \emph{escape} edits mainly make loops end; \emph{weak}: both changes small; \emph{both}: both large; \emph{none}: neither detectable. L15H7: head 7 of layer 15.}\label{tab:edits}
\centering\footnotesize
\setlength{\tabcolsep}{2.5pt}
\begin{tabular*}{\columnwidth}{@{\extracolsep{\fill}}l>{\raggedright\arraybackslash}p{2.4cm}rrl@{}}
\toprule
 & & runs that & loops that & \\[-1pt]
name (made by) & weights changed & loop & end & class \\
\midrule
\multicolumn{5}{@{}l}{\emph{Edits made by an editor (Qwen3.5-0.8B)}} \\
\begin{tabular}[t]{@{}l@{}}\ePubA{}\\[-1pt](Astra, \cite{takehi2026sparks})\end{tabular} & loop direction out of 30 matrices (L8--22) & $-7$ & $+6$ & weak \\
\dotrow
\begin{tabular}[t]{@{}l@{}}\ePubB{}\\[-1pt](Astra, \cite{takehi2026sparks})\end{tabular} & attention head L15H7 zeroed & $-6$ & $+3$ & weak \\
\dotrow
\begin{tabular}[t]{@{}l@{}}\ePubC{}\\[-1pt](Astra, \cite{takehi2026sparks})\end{tabular} & loop direction out of 64 columns each of L15, L19 MLPs & $-44$ & $+64$ & both \\
\dotrow
\begin{tabular}[t]{@{}l@{}}\eScale{}\\[-1pt](Astra, ours)\end{tabular} & L19 MLP neuron 11 column $\times(-12)$ & $-3$ & $+45$ & escape \\
\dotrow
\begin{tabular}[t]{@{}l@{}}\eRewrite{}\\[-1pt](Astra, ours)\end{tabular} & L19 MLP neuron 11 column rewritten & $-7$ & $+42$ & escape \\
\dotrow
\begin{tabular}[t]{@{}l@{}}\eNine{}\\[-1pt](Astra, ours)\end{tabular} & L16 MLP neuron 998 column rewritten & $-45$ & $+7$ & prevention \\
\dotrow
\begin{tabular}[t]{@{}l@{}}\eHorizon{}\\[-1pt](Astra, ours)\end{tabular} & \alog$\,+\ln4096$ at four \gdn heads & $-53$ & $+27$ & prevention \\
\dotrow
\begin{tabular}[t]{@{}l@{}}\eGLM{}\\[-1pt](GLM-4.7, ours)\end{tabular} & L23 attention, $3\times10^{-4}$ relative & $-1$ & $-1$ & none \\
\midrule
\multicolumn{5}{@{}l}{\emph{Edits we construct}} \\
\nTE{} & \multicolumn{4}{>{\raggedright\arraybackslash}p{5.4cm}@{}}{\eHorizon{} at the same heads of 2B (\xref{\S}{sec:horizon:2b})} \\
\dotrow
\nRule{} & \multicolumn{4}{>{\raggedright\arraybackslash}p{5.4cm}@{}}{same change, heads from a base-only rule (\xref{\S}{sec:horizon:rule})} \\
\dotrow
\nRW{} & \multicolumn{4}{>{\raggedright\arraybackslash}p{5.4cm}@{}}{random write at 2B's \nN{} counterpart (\xref{\S}{sec:escape:transfer})} \\
\midrule
\multicolumn{5}{@{}l}{\emph{Places in the model}} \\
\nN{} & \multicolumn{4}{>{\raggedright\arraybackslash}p{5.4cm}@{}}{L19 MLP neuron 11, a repetition detector (\xref{\S}{sec:escape:detector})} \\
\dotrow
\nEH{} & \multicolumn{4}{>{\raggedright\arraybackslash}p{5.4cm}@{}}{L12H12, L13H4, L14H7, L14H9 (\xref{\S}{sec:horizon:origin})} \\
\dotrow
\nCH{} & \multicolumn{4}{>{\raggedright\arraybackslash}p{5.4cm}@{}}{four induction attention heads of 2B (\xref{\S}{sec:mechanism:parallel})} \\
\bottomrule
\end{tabular*}
\end{table}

\paragraph{Models}
Qwen3.5-0.8B (the edited model), 2B, 4B and 9B, their pre-trained checkpoints, and Gemma~3 270M~\cite{gemma2025gemma3}
for the escape analysis; \xref{\S}{sec:escape:transfer}'s limit tests add three 27B models~\cite{qwen2026qwen36,qwen2026qwen38}, Falcon-H1~\cite{zuo2025falconh1} and Olmo-Hybrid~\cite{merrill2026olmohybrid}. The planned recurrence controls Qwen3-4B~\cite{qwen2025qwen3} and Nemotron-3-Nano-4B~\cite{nvidia2025nemotronh} leave too little headroom to test (\xref{\S}{sec:mechanism:hy}). Checkpoints are pinned by revision and SHA-256.

\paragraph{Data}
The \emph{development set} is 256 MATH-train and 256 GSM8K-train~\cite{cobbe2021gsm8k} problems chosen pseudo-randomly (by a hash of the problem), one sample each. MATH-500 has 500
test problems~\cite{hendrycks2021math,lightman2024verify}. Both are development data: we had inspected the edits of~\cite{takehi2026sparks}
and selected analyses on them. OlympiadBench~\cite{he2024olympiadbench} (674 text problems in the evaluator's
release) is our held-out set. No edit or analysis of the held-out test was selected on it; base runs and runs of two constructed 2B writes (\xref{\S}{sec:escape:transfer}) on it predate that test (\xref{\S}{sec:heldout}). Our copying probe uses 144 synthetic items (tables, code, prose) to copy verbatim; greedy, thinking off.

\begin{figure}[t]
\centering
\includegraphics[width=\columnwidth]{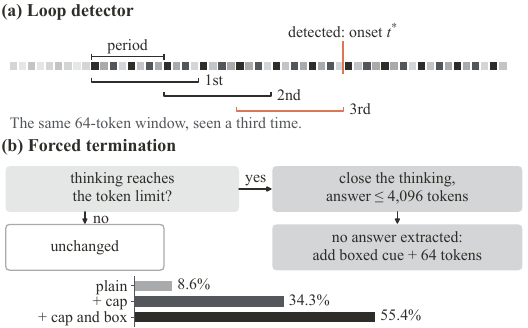}
\caption{How loops and forced termination are measured. (a)~A run loops once the same 64-token window of its thinking occurs a third time, at onset $t^{\ast}$; the period is the shift between repeats (schematic strip). (b)~A run that reaches the token limit must close its thinking and answer; a boxed cue follows if no answer is extracted. Bars: the 0.8B base on MATH-500.}
\label{fig:measure}
\end{figure}
\paragraph{Decoding}
The \emph{frozen protocol} is the evaluator released with the original edits, unchanged: temperature 0.6, top-$p$ 0.95, top-$k$ 20, presence penalty 1.5,
thinking on, 32{,}768 tokens, four samples per problem, graded by \texttt{math-verify}, served with vLLM~\cite{kwon2023vllm}.
Under it, 4B and 9B rarely hit the token limit on MATH-500 (2--3\% of samples), so for those models we use a greedy variant (temperature 0, no presence penalty, one sample).
The grader reads the answer after the thinking; if the thinking never closes, it takes the last boxed answer inside it. This fallback
credits 1.4\% of 0.8B development-set base samples, at most 0.1\% at 2B, and 11.8\% and 8.8\% of greedy 4B and 9B base samples.
Counting them as wrong changes the sign of none of the 19 gains we regraded and raises the greedy 4B and 9B \nRule{} gains to
$+21.2$ and $+22.2$\pp. \emph{Forced termination} (\emph{forcing} for short) is a decoding wrapper (\xref{Figure~}{fig:measure}b).
If thinking reaches the token limit, it closes the thinking and generates an answer of up to 4{,}096 tokens. If a generation, original or forced, then stops at a length limit with no extractable answer,
it appends ``The final answer is \verb|$\boxed{|'' and generates up to 64 tokens.
On 0.8B MATH-500, forcing closes 92\% of base thinking and appends the cue to 65\%. It is more than a stop, since it also prompts for a boxed answer. We use it as the reference for edits that might act only by ending loops.

\paragraph{Statistics}
An explanation chosen after a result is seen fits that result by construction. We therefore fixed each test's hypotheses, predictions, samples, seeds and analysis script before running it, so that every prediction could fail; other numbers are descriptions; the artifact's record lists each test and the predictions that held or failed.
Comparisons are paired by problem: $\pm$ is one paired standard error, brackets are 95\% problem-bootstrap intervals (2{,}000 resamples, one fixed seed per analysis), and \emph{detectable} means that the interval (or $\pm2$ standard errors) excludes 0.  We verified our instrumentation
against the native implementations (patched against full forward passes, our logits against the serving
engine's greedy tokens). Measurements on fixed text (teacher-forced) or on short continuations only probe mechanisms; behavioural claims rest on full generations.

\section{Escape Edits Hijack a Repetition Detector}\label{sec:escape}

\subsection{Runs of one editor converge on a few sites}\label{sec:escape:sites}
An edit can act on loops in two ways: fewer samples form a loop (\emph{prevention}), or more looped samples finish
(\emph{escape}): a looped sample \emph{finishes} when it ends before the token limit. We measure both on the development set (\xref{\S}{sec:setup}) against the base (\xref{Table~}{tab:edits}). Every edit except \eGLM{} shows a detectable escape
component, and every edit except \eScale{} and \eGLM{} a detectable prevention component; they differ in which
component is large and where they write. Edits that rewrite neuron~11 of the layer-19 MLP (below) mainly let loops
finish: \eScale{} still forms a loop in 87.7\% of samples, not distinguishable from the base (90.6\%; $-2.9$\ci{-6.5}{0.4}),
yet 46.8\% of its looped samples finish (base 1.3\%). We call these \emph{escape} edits. Two edits elsewhere mainly prevent loops (\eNine{} $-45$ and \eHorizon{} $-53$ points), and a loop that does form ends in 9\% and 28\% of cases;
we call these \emph{prevention} edits. On development-set problems where the edit finishes and the forced base answers, \eScale{} is 4.1 points less accurate (91.3\% vs 95.4\%; difference
\ci{0.5}{8.3}) and \ePubC{} 5.0\ci{0.9}{9.0}; for \eRewrite{}, \eNine{} and \eHorizon{} it is not distinguishable from 0. Of the eight editor-made edits of \xref{Table~}{tab:edits}, two are escape and two prevention edits (one component above 40 points, the other below 30); \ePubC{} is large in both, and three change little. With $E$ the share of looped runs that finish, the two shares combine into $F=(1-L)+LE$, the share of runs that do not end in a capped loop. An edit's accuracy change is $(a_f-a_u)\,\Delta F$ plus a remainder, with $a_f$, $a_u$ the base's accuracies inside and outside $F$ (\xref{Theorem~}{thm:mediation} with this split). With no fitted coefficient, this term predicts the MATH-500 change of 54 edits at 0.8B and 55 at 2B, harmful ones included, within 2.1 and 2.0\pp on average, 14.2\pp at most: escape and prevention are two ways to move $F$. For another group's edit~\cite{hu2026exploring}, rebuilt from their specification, it predicts $27.0$ of a $29.0$\ci{25.9}{32.0}\pp gain. On OlympiadBench it ranks the arms at 2B, not at 9B or over four sizes (Spearman 0.83, 0.10, 0.60; mean error 4.5, 1.7 and 3.8\pp). On MATH-500 the remainder is negative for \ePubC{} ($-8.0$\ci{-13.3}{-2.2}\pp: runs new to $F$ below $a_f$), not for \eScale{} ($+1.4$\ci{-1.1}{4.0}); the base is right in all 156 runs that it ends unaided, and none of 21 edits detectably lowers accuracy on runs that both end unaided. Separate runs of one editor converge. Two of them (\eScale{} and \eRewrite{}) rewrite the output column of neuron~11 of the layer-19 MLP
(\emph{n11}). Two others rewrite neuron 998 at layer 16, and several runs, including \ePubB{}, ablate attention head L15H7. \ePubC{}
removes a loop direction from 64 columns at each of layers 15 and 19; its escape does not run through \nN{}
(\xref{\S}{sec:escape:p50c}).  \eScale{} multiplies its 1{,}024-entry column by $-12$ (within 2\%) and changes nothing else. What we say of escape edits below (one neuron, at which random writes also end loops) holds for the two \nN{} edits.

\subsection{\texorpdfstring{\nN{}}{n11} neuron measures repeat length}\label{sec:escape:detector}
On synthetic sequences \nN{} stays near zero at the first occurrence of a passage ($+0.04$ to $+0.09$) and turns
increasingly negative with each verbatim repeat ($-0.74$, $-1.72$, $-2.04$, $-2.18$ over four repeats of a random
32-token block). Shuffled repeats leave it at $+0.2$.
Its activation tracks how long the current suffix matches earlier text: at equal match length, changing the layout of
the blocks moves it by at most 0.10, and it levels off beyond a match of about nine
tokens. On fresh
generations, the number of earlier occurrences of the current 8-token suffix predicts its activation (AUC 0.90).
The detector depends on three upstream heads: an attention head that attends to the duplicate token (L3H7) and two
\gdn heads (L10H2, L14H14). Ablating any one removes 53--58\% of the response; ablating any two removes 90--99\%, where independent effects would remove about 80\%; the neuron's gate-times-value product, given the measured remaining inputs, reproduces all six removals within 3.6 points. \nN{} is not special to the edited model. It is already a top-0.12\%
repetition detector in the pre-trained Qwen3.5-0.8B checkpoint (later training barely changed its column: cosine 0.996).
In the model we edit it ranks 45th of 86{,}016 MLP neurons by how well its activation separates repeated from fresh text, and has the highest loop selectivity in layer 19 (loop-to-non-loop RMS activation ratio 5.12; the next is 3.58).

\subsection{The break is generic}\label{sec:escape:generic}
If the editor had found a special direction that ends loops, other directions of the same norm at the same neuron
should fail to end them. We wrote 33 directions into \nN{}'s column at the size of \eScale{}'s write (which scales the column by $s=-12$) and measured their internal effect (artifact record, T52): the original column, 16 Gaussian directions and 16 other layer-19 columns. For 21 of them (the
original, the 16 Gaussian directions and four other columns) we also generated on the development set. All 21 make looped runs end: the share of looped runs that finish rises from 1\% to 25--90\% (all CIs above 0, Bonferroni over 21), while in 9 of the 21 (11 with that correction) the share of runs that loop does not change detectably. Accuracy ranged from 0.23 to 0.49; the editor's direction (0.451) lies above the Gaussian mean
and below five Gaussian directions (\xref{Figure~}{fig:generic}).
The location supplies the break; the direction changes how many runs close. Many directions thus induce escape; the editor's is not thereby equivalent to random.

The location matters through the neuron's activation. We wrote one Gaussian direction, at the same average write size inside loops,
through \nN{} and through three other layer-19 neurons of lower loop selectivity (3.58, 1.61, 1.07). Accuracy fell from 0.441 to 0.305, 0.035 and 0.000, and looped runs that finish rose by 51, 32, 3 and $-1$\pp: escape and damage follow the neuron's loop selectivity.
The edit also has a dead zone: scaling the column by $s=0.5$, $0$ (zeroing it), $-1$ or $-3$ adds almost no closing by ending loops (at most 0.012, against 0.657 at $s=-12$, where 73\% of looped runs close their thinking and 47\% finish; development set, no CIs), although closing overall and accuracy rise by 2 to 3 points. Inside loops the write is gated: \nN{}'s median absolute activation is 14 times larger inside early loops than in the thinking before them. At
$s=-12$ the loop's next token loses a mean 0.35 nats.

\keybox{\textbf{At \nN{}, loop selectivity, not a special direction, ends loops.} All 21 directions written into \nN{} make looped runs end, and the
editor's direction lies among the random ones in accuracy.}

\subsection{The copy tax}\label{sec:escape:tax}
\begin{figure}[t]
\centering
\includegraphics[width=\columnwidth]{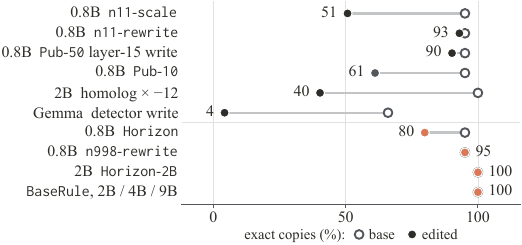}
\caption{Greedy exact copying on 144 synthetic items before and after each edit or write. Dark: escape-site writes;
gray: \ePubA{}; orange: prevention.}
\label{fig:tax}
\end{figure}
A detector of repeated text fires on legitimate repetition too. On 144 synthetic items that ask the model to copy a
table, code or prose verbatim (\xref{Figure~}{fig:tax}), \eScale{} lowers greedy exact copying from 95.1\% to 50.7\%
and the log-likelihood of the copy by $0.044\pm0.005$ nats per token. The prevention edit \eHorizon{} costs
$(1.9\pm0.9)\times10^{-5}$ nats per token, about 2{,}000 times less; its exact-copy rate still falls to 79.9\%
($-15.3\pm3.0$\pp), but every extra failure is a prose item where the model also copies the instruction line: a task-boundary
error, not a failure to copy. At 2B, 4B and 9B, the \nRule{} edits
(\xref{\S}{sec:horizon:rule}) and their controls copy all 144 items exactly, at a likelihood cost of at most
$6\times10^{-5}$ nats per token, about 500 times less than the 2B homolog's $-12$ write (0.031; \xref{\S}{sec:escape:transfer}); at 0.8B \nRule{} costs $2.6\times10^{-4}$ nats but no exact copying ($+3.5$\ci{0.0}{6.9}\pp), while its matched control loses $2.8$\ci{0.7}{5.6}\pp. \nN{}'s tax rises steeply with the scale: the tested $|s|\le8$ cost at most $1.05\times10^{-3}$ nats, $s=-12$ costs 0.044 and $s=-24$ costs 2.06. The detector's activation separates loops from reasoning
text (AUC 0.95) but not loops from tables to be copied (AUC 0.57).

We also probed the other edits of \xref{Table~}{tab:edits} and the parts of \ePubC{}.
Its layer-15 write, which carries its escape (\xref{\S}{sec:escape:p50c}), reads a detector of the
same kind as \nN{} (loops against reasoning text AUC 0.955\ci{0.934}{0.973})
and alone lowers exact copying by 4.9\ci{1.4}{8.3}\pp. The tax depends on what is written, not only on which detector the write uses:
\eRewrite{} rewrites \nN{}'s column with a smaller change (norm 2.2 vs 3.6) and escapes about as much as \eScale{}, yet its
exact-copy change is small ($-2.1$\ci{-4.9}{0.0}\pp); its likelihood cost ($0.010$ nats per token) is a quarter of \eScale{}'s. All 16 Gaussian directions written to \nN{} at \eScale{}'s scale lose 35 to 70\pp, 15 of them more than \eScale{}.  Answers pay too: on MATH-500 problems that the base leaves unfinished and both edits finish, \ePubC{}, which writes to \nN{}, is $3.2$\ci{0.7}{5.8}\pp less accurate than \eHorizon{}. Of 20 distinct edits of the release and our editor runs, nine lower exact copying, by 6 to 65\pp. \ePubA{} loses 34.0\ci{25.7}{43.1}\pp; \eNine{} none.

\keybox{\textbf{An escape edit can tax legitimate copying.} \eScale{} halves exact copying (95.1\% to 50.7\%), while the smaller write of \eRewrite{} changes it little; \nRule{} copies
every item exactly at 2B, 4B and 9B, where the probe is at ceiling.}

\subsection{Under forced termination, \texorpdfstring{\eScale{}}{n11-scale} falls below the base}\label{sec:escape:decoding}
An escape edit ends a looped generation; we find no sign that it improves what comes before. When we cut \eScale{}'s looped generations at loop onset and force an answer (development set), accuracy is $10.6\pm1.7$\pp higher than when the edit closes the thinking on its own: 38\% of these runs run out of tokens before an answer; the rest match the forced answers (83.4\% vs 83.2\%).
On frozen-protocol MATH-500 forced \eScale{} is
\emph{below} the forced base ($-3.2\pm1.0$\pp), and forced \eHorizon{} above it
($+9.1\pm1.1$\pp; \xref{\S}{sec:horizon:origin}).  Raising the base's temperature from 0.6 to 0.9 lifts its plain accuracy from 8.6\% to 18.7\% and leaves its forced accuracy
unchanged (55.4\% vs 55.1\%). \eHorizon{}'s forced advantage persists at 0.9 ($+9.1\to+10.2$\pp). On held-out OlympiadBench the contrast holds: forced, \eScale{} is $2.2$\ci{0.8}{3.5}\pp below the forced base and \eRewrite{} not above it ($-1.4$\ci{-2.7}{0.0}), while \ePubC{}, \eNine{} and \eHorizon{} are 4.2, 3.7 and 8.2\pp above. 

\begin{figure}[t]
\centering
\includegraphics[width=\columnwidth]{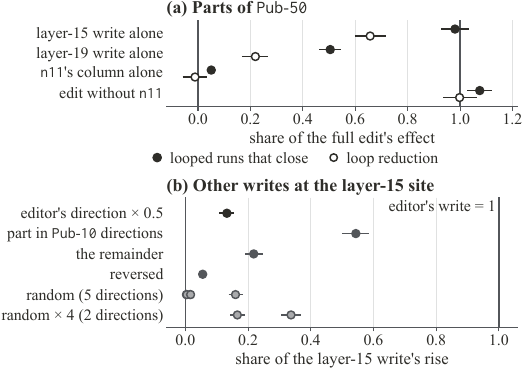}
\caption{\ePubC{} on MATH-500 (frozen protocol, 2{,}000 samples per arm), with 95\% problem-bootstrap
CIs. (a)~Share of the full edit's effect that each part gives alone. (b)~Other writes at the layer-15 site, as a share
of the rise in closed looped samples under the editor's write; the two parts are rescaled to the editor's size.}
\label{fig:published}
\end{figure}
\subsection{\texorpdfstring{\ePubC{}}{Pub-50} ends loops at another site}\label{sec:escape:p50c}
\ePubC{} changes the layer-15 and layer-19 MLP down-projections, each by a rank-one change over 64
columns; in effect it adds one neuron per layer, whose output is written along one direction. Its largest column
change is \nN{}'s. We split it on MATH-500 into its layer-15 write, its
layer-19 write, \nN{}'s column alone and the edit without \nN{}'s column, and express each part's effect as a share of the full edit's, with a 95\% CI
(\xref{Figure~}{fig:published}a). The layer-15 write alone gives all of the edit's rise in looped samples that close
their thinking (0.98\ci{0.93}{1.03}) and two thirds of its loop reduction. \nN{}'s column alone gives 0.05 of the rise,
and removing it from the edit raises accuracy by 3.0\ci{1.3}{4.8}\pp. The two writes do not split into a prevention part and a closing part: the layer-15 write does both. Under forced termination the full edit,
each write alone and the edit without \nN{} stay above the forced base ($+2.0$ to $+5.9$\pp, all CIs above 0); \nN{}'s
column alone does not.

Does this site, like \nN{}, end loops whatever it writes? Keeping the input of the neuron that the layer-15 write adds, we changed the direction
and the size of what it writes (\xref{Figure~}{fig:published}b). At the
editor's size, five Gaussian random directions give at most 0.16\ci{0.14}{0.18} of the write's rise and the reversed
write 0.06. At four times that size, two random directions give 0.17 and 0.34, and under forced termination they fall
34.5 and 40.3\pp below the forced base. Split into the part in the six-dimensional span of \ePubA{}'s directions and the remainder, each part gives less than the whole write
scaled to the same size. So the closing rise needs the editor's direction; size matters as well.

\keybox{\textbf{\ePubC{} ends loops at another site}, its layer-15 write, and there the direction matters: random directions give at most 0.34.}

\subsection{The benefit did not transfer to the homologs}\label{sec:escape:transfer}
\begin{figure}[t]
\centering
\includegraphics[width=\columnwidth]{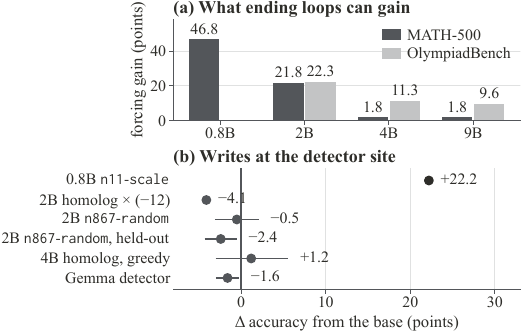}
\caption{Transfer of the escape benefit. (a)~Accuracy gained by forcing the base to answer, by model size (frozen protocol). (b)~Accuracy change of writes at the detector neuron or its homolog; points without a bar have no interval, and the Gemma bar is $\pm1.96$ standard errors. \xref{Table~}{tab:transfer} gives the details.}
\label{fig:transfer}
\end{figure}
\paragraph{Qwen3.5-2B}
The 2B model of the same family has a clear homolog, a neuron whose activations match \nN{}'s: layer-19 neuron 867 ($r=0.93$). On the development set, scaling its column by $s=-6$, $-12$, $-24$ or $-48$ never detectably lowers the share of capped samples ($+1.4$ to $+14.6$\pp). On this set plain accuracy shows no detectable change at $-6$ and $-12$ ($-1.2\pm1.6$\pp at $-12$) and falls at larger scales. The tax
transfers: at $-12$ exact copying falls from 100\% to 40.3\%. On MATH-500 under the frozen protocol the $-12$ write lowers accuracy by 4.1\pp{} (\xref{Figure~}{fig:transfer}b) and adds loops (0.302 to 0.373) and the $-24$ write doubles them (0.630). The $-24$ write also lets more looped samples
finish ($+26.7$\ci{22.3}{31.0}\pp), but the capped share still rises ($+7.8$\ci{4.8}{10.7}\pp) and accuracy falls
from 67.3\% to 43.0\%. The homolog's write is weaker inside loops (0.41 times \nN{}'s excess over other text).

A random direction written at n867 does break 2B loops. One (\nRW{}, chosen on the development set among three) cut loops from 0.302 to 0.182 in new MATH-500 runs at no net
accuracy change ($-0.5$\ci{-3.1}{+2.1}\pp). We sort problems by whether the base loops, using half of the base samples to sort and the other half to score (\xref{Theorem~}{thm:ledger}): \nRW{} gains $13.8$\pp where both sorting samples loop and loses $4.9$\pp where neither does.
Carrying the same write to a more loop-selective layer-12 neuron adds loops (to 0.852) and loses 54\pp. Nor did a search find a better site: of 32 neurons shortlisted from 1{,}387 loop-active MLP neurons, the write at the one that most raises the log-probability of closing at loop onset relative to a control window (teacher-forced; that neuron, sign reversed) does not beat n867 on loops outside the search ($+0.83$\ci{-0.51}{2.18} nats), and in generation doubles the loop share ($+31.9$\ci{28.6}{35.1}\pp) and loses 27.9\pp. On OlympiadBench \nRW{} again cuts loops but loses accuracy and, forced, is 12.7\pp below the forced base (\xref{\S}{sec:heldout}).

\paragraph{Qwen3.5-4B and Gemma}
4B has a homolog too (layer 30, neuron 47; $r=0.87$). Under greedy decoding, where the base loops in 46\% of
MATH-500 samples, its $-12$ write changes neither loops ($-1.8$\ci{-6.8}{+3.2}\pp) nor accuracy
($+1.2$\ci{-3.0}{+5.6}\pp) detectably, nor on held-out OlympiadBench ($+1.5$\ci{-2.1}{5.2}\pp); exact copying falls from 100\% to 97\%. In Gemma 3 270M (MATH-500, Gemma protocol of~\cite{takehi2026sparks}: 8{,}192 tokens, lenient grading), a write to its detector (layer 10, neuron 213) at $s=-6$ lowers the capped share ($-3.0\pm0.8$\pp) and taxes copying (exact 66.0\% to 4.2\%), but lowers
accuracy ($-1.6\pm0.7$\pp; $-4.8$\pp{} at $s=-24$).

\paragraph{Headroom}
We bound the gain of any edit that acts only on loops by the base's share of samples that reach the limit times the accuracy of rescued samples, plus error terms (\xref{Theorem~}{thm:headroom}), and estimate that accuracy by forced accuracy. On frozen-protocol MATH-500 the forcing gain falls from 46.8\pp (0.8B) to 21.8 (2B) and 1.8\pp{} (4B, 9B; \xref{Figure~}{fig:transfer}a); on OlympiadBench it is 11.3 and 9.6\pp at 4B and 9B (\xref{\S}{sec:heldout}). In Gemma (MATH-500) the bound's product is 0.10\pp. 

\paragraph{Models with less headroom}
Under the frozen protocol 0.95\% of MATH-500 runs hit the token limit in Qwen3.5-27B, 0.45\% in Qwen3.8-27B and 1.1\% in Olmo-Hybrid-Think-SFT-7B: a loop edit gains about 1\pp or less there.  On OlympiadBench forcing adds 6.8 and 7.1\pp in the two 27B models, in runs capped without a loop (13.5\% and 16.1\% capped, 2.9\% and 1.6\% looped): \nRule{} in Qwen3.5-27B gains $+0.1$\ci{-0.9}{1.1}\pp. In Qwen3.6-27B, chosen for its capped share by a two-sample screen there (four-sample run: 22.3\%; 4.4\% looped), it gains $2.2$\ci{1.0}{3.5}\pp, $1.3$\ci{0.1}{2.6} above its control with no detectably fewer loops; a second seed gives $1.4$\ci{0.4}{2.4} and $0.7$\ci{-0.3}{1.7}, 65{,}536 tokens $1.6$\ci{0.5}{2.8}, and Minerva~\cite{lewkowycz2022solving} nothing ($+0.5$\ci{-1.1}{2.0}).  Falcon-H1-Tiny-R-90M caps 17.1\% of its MATH-500 runs, but forcing adds 1.1\pp and \nRule{} on its Mamba2 heads nothing ($-1.9$\ci{-4.0}{0.1}\pp); in Olmo (OlympiadBench, 3.4\% loops) a MATH-train rule matches its control's loop share ($0.0$\ci{-0.8}{0.8}\pp).  Over 17 settings from 90M to 27B with a forced base and edited arms, no plain run of 228 arms detectably exceeds it, and a setting's largest gain follows its headroom (Spearman $0.93$\ci{0.73}{0.99} over settings).  9B has a late MLP neuron at least as loop-selective as \nN{}. Six writes to it gain at most 0.5\pp under the frozen protocol (two samples), 9.1\pp or more below forcing on OlympiadBench. The one that lowers loops ($-1.5$\ci{-2.6}{-0.3}\pp) cuts exact copying (four-item texts) from 100\% to 6.9\%, and five of six by 30\pp or more. Greedy, the three smaller writes gain up to $5.8$\ci{1.6}{10.0}\pp, 14.2\pp below forcing; on held-out OlympiadBench two gain $1.9$\ci{-1.3}{5.2} and $3.9$\ci{0.1}{7.6}\pp, over 20\pp below it. On 0.8B \eHorizon{} and \nRule{} bases (frozen-protocol MATH-500; headroom 14.8, 25.4 vs 46.8\pp), both \nN{} edits, \ePubC{} and a random \nN{} write gain less than alone, no plain run detectably above forcing. On \eHorizon{} \eScale{} gains 2.8\pp and loses 43.1\pp of exact copying; on \nRule{} it loses 16.0\pp (44.4 alone): \nRule{}'s L13H13 weakens \nN{}'s activation.

\keybox{\textbf{The escape benefit did not transfer to the homologs}: the writes at the 2B and 4B homologs and at Gemma's detector bring no detectable accuracy gain (the 4B interval reaches $+5.6$\pp); 9B writes gain up to 5.8\pp under greedy decoding, 14\pp below forcing.}

\section{A Prevention Edit Truncates a Recurrent Memory Horizon}\label{sec:horizon}

\subsection{\texorpdfstring{\eHorizon{}}{Horizon} is four scalars}\label{sec:horizon:origin}
\eHorizon{} (\xref{Table~}{tab:edits}), an edit that the editor found in one of our 50-pass runs,
changes four numbers in Qwen3.5-0.8B. It adds $\ln 4096$ to \alog of the \gdn heads
L12H12, L13H4, L14H7 and L14H9 (layer and head index), and changes no other weight. By \xref{Theorem~}{thm:edit} this divides each head's $e$-folding time by 4096 for every input. At zero input their horizons are about 550--2{,}550 tokens, placing them in the top 2--17\% of the model's 288 \gdn heads (median 21 tokens). After the edit the
zero-input horizon is below one token. We call these four heads the \emph{\nEH{}}; \eScale{} edits
none of them. On real text the input also moves the gate, but heads largely keep their order (Spearman 0.95--0.96 from 0.8B to 9B); the \nEH{} rank 2nd, 27th, 90th and 30th of 288 there (22nd, 40th, 50th and 5th at zero input), and the edited L12H12 keeps about 57 tokens.

\paragraph{A graded dose}
We rebuilt the edit with divisors $c\in\{4, 32, 256, 4096\}$ (the \emph{dose}) and ran each on the development set (one sample each, frozen decoding). Loops fall monotonically in $\log c$ (Spearman $-1$): by 5.5, 16.6, 35.2 and 52.5\pp
from a base loop share of 90.6\%. Accuracy rises by 6.4, 21.7, 39.8 and 48.0\pp from 9.8\%. 
One head gives most of the effect: truncating L12H12 alone gives 61\%\ci{53}{68} of the full loop
reduction, more than each other head alone (8--13\%; every paired difference's CI above 0), and the four heads' separate
shares sum to 91\%\ci{73}{108}, not distinguishable from the full edit.

\paragraph{Removing the head adds little}
On the development set, removing L12H12 (zeroing its output) does not lower the capped share detectably more than truncating it ($-1.2\pm2.1$\pp). Removing all four cuts more loops than truncating them ($-6.3\pm2.1$\pp; accuracy $+5.5\pm1.9$\pp); the other three heads' short-range output also supports loops.

\paragraph{An advantage beyond forced termination}
An edit that only made the model stop sooner would do about as well as forcing the stop, not better. We therefore compare edits against forced termination (\xref{\S}{sec:setup}).
On MATH-500 forced \eHorizon{} beats the forced base by $+9.1\pm1.1$\pp, while the escape edit
\eScale{} (\xref{\S}{sec:escape}), forced, falls $3.2\pm1.0$\pp below it. Forced, the MLP prevention edit \eNine{} is $6.2$\ci{4.2}{8.4}\pp above the forced base. Forcing adds 46.8\pp to the base and 14.8\pp to
\eHorizon{}, so with forcing applied to both the edited model stays ahead. Without the boxed cue the advantage is larger ($+21.3$\ci{18.5}{23.9}\pp; 2B \nRule{} on OlympiadBench $+8.4$\ci{6.6}{10.1} against $+4.3$), and \eScale{} draws level ($+0.9$\ci{-0.8}{2.8}\pp). Of the $+9.1$\pp, 69\% lies in runs that the base loops through and the edit finishes: there the edit's answer is right in 79.5\% of runs, the base's forced answer in 67.3\%. \ePubC{}, \nRule{} and the edit of~\cite{hu2026exploring} are also more accurate there (66--90\% against 61--80\%; 43\% of 0.8B \nRule{}'s 7.2\pp, \xref{\S}{sec:horizon:rule}), and gain there on OlympiadBench and Minerva.

\keybox{\textbf{\eHorizon{} is four scalars} that divide the horizon of four \gdn heads by 4096. With forced
termination applied to both, the edited 0.8B model stays $9.1$\pp ahead.}

\subsection{Transfer by index to 2B}\label{sec:horizon:2b}
Qwen3.5-0.8B and 2B share \gdn timescales. Training after the pre-trained checkpoint left \alog and the decay bias unchanged
in both models, while every other tensor moved. Across them, per-layer \alog correlates at
$r=0.93$--$0.99$, and the same-index 2B head is the best same-layer output match for 93\% of the 288 heads, the \nEH{} included.

We therefore applied the same edit, $+\ln4096$ at the same four indices, to Qwen3.5-2B (\nTE{}), with an
\alog-matched control set (the \emph{matched control}: the same-layer head with the nearest \alog). On MATH-500 under the frozen
protocol \nTE{} raises accuracy from 67.3\% to 83.5\% ($+16.2\pm1.3$\pp) and lowers the share of runs that reach the token limit (the \emph{capped share}; here close to $L=0.302$) from 32.2\% to
14.4\%. The matched control instead lowers accuracy ($-3.4\pm0.9$\pp) and adds capped runs ($+3.7\pm1.0$\pp). Unlike in 0.8B,
the 2B gain on MATH-500 stays within what forced termination gains. \nTE{} recovers 74\% of the forcing gain; forced, it is $+1.4$\ci{-0.15}{2.9}\pp from the forced base on MATH-500 and $+3.1$\ci{1.6}{4.5}\pp above it on held-out OlympiadBench (\xref{\S}{sec:heldout}).
On our synthetic copy items \nTE{} keeps greedy exact copying at 100\%, at a cost of $1.6\times10^{-4}$ nats per token.

\subsection{A one-way switch}\label{sec:horizon:oneway}
\begin{table}[t]
\caption{Horizon dose at the \nEH{} (edited) and their matched controls in Qwen3.5-2B (MATH-500, frozen protocol, 2{,}000 samples). $\div c$ divides the
horizon by $c$; $\times16$ lengthens it. Changes from the base in percentage points with 95\% problem-bootstrap CIs.
Base: $L=0.302$, accuracy 67.3\%.}\label{tab:dose}
\centering\small
\setlength{\tabcolsep}{2.6pt}
\begin{tabular}{@{}llrll@{}}
\toprule
heads & dose & $L$ & $\Delta L$ & $\Delta$acc \\
\midrule
edited & $\times16$ & 0.304 & $+0.2$\ci{-1.9}{+2.3} & $-1.4$\ci{-3.1}{+0.3} \\
edited & $\div32$ & 0.214 & $-8.8$\ci{-11.0}{-6.7} & $+12.1$\ci{+10.1}{+14.4} \\
edited & $\div256$ & 0.157 & $-14.6$\ci{-17.3}{-12.0} & $+15.6$\ci{+13.3}{+18.2} \\
edited & $\div4096$ & 0.143 & $-16.0$\ci{-18.8}{-13.2} & $+16.2$\ci{+13.6}{+18.8} \\
control & $\times16$ & 0.360 & $+5.8$\ci{+4.0}{+7.8} & $-7.1$\ci{-8.9}{-5.3} \\
control & $\div4096$ & 0.362 & $+6.0$\ci{+4.1}{+8.0} & $-3.4$\ci{-5.4}{-1.6} \\
\bottomrule
\end{tabular}
\end{table}
If the \nEH{}' long memory sustains loops, lengthening it might add loops. It does not (\xref{Table~}{tab:dose}). Truncation is graded ($\div32$: 55\% of the full loop reduction; $\div256$: 91\%). Lengthening the horizon 16-fold has no detectable effect on loops or accuracy.
On real text the 2B \nEH{}'
horizons already exceed the median loop period of 176 tokens. The control heads add loops in both directions. 

A shorter memory could hurt long documents; we find no added late loss. On 24 loop-free 2B texts of at least 8{,}192 tokens (teacher-forced), \nTE{} does not widen
the gap between the loss beyond position 2{,}048 and over the first 256 positions (change $-0.012$\ci{-0.018}{-0.007} nats per token), though it raises the loss everywhere (by 0.008--0.023).
On a battery calibrated on the bases (copying, retrieval, variable tracking; margin 2 points) \nRule{} is non-inferior or better at 9B and, with one cell undecided, at 2B; it loses $3.1$\ci{1.1}{5.1} points of copying at 0.8B (its control 4.0) and, at 4B, $2.4$\ci{0.7}{4.0} of retrieval and $6.8$\ci{3.9}{9.5} of variable tracking; \eScale{} loses 14.2 points of copying and the 2B homolog's $-24$ write 70.6; on an earlier battery \eHorizon{} lost $5.2$\ci{3.7}{6.6} points of variable tracking. At $\div32$ \nRule{}'s costs are gone (0.8B copying $+4.4$\ci{2.4}{6.6}; 4B retrieval $+0.3$\ci{-0.7}{1.2}, variable tracking $+1.3$\ci{-0.5}{3.2}), with 26\% and 53\% of the loop reduction; at $\div256$ both 4B costs remain ($-1.5$\ci{-2.9}{-0.1}, $-3.5$\ci{-5.9}{-0.9}). On OlympiadBench 4B $\div32$ keeps $3.9$\ci{2.7}{5.1} of the 5.2\pp gain ($9.2$\ci{5.3}{12.9} of 11.7 greedy), 3.2 and 9.2\pp over control.

\subsection{\texorpdfstring{\nRule{}}{BaseRule} transfers from 0.8B to 9B}\label{sec:horizon:rule}
The index match stops at 2B. Qwen3.5-4B and 9B form a second family of parameters: their \alog values correlate with each
other (median $r=0.99$) but not with those of 0.8B or 2B (2B vs 9B untested; at most one of 18 layers above a permutation null). 4B heads match the \nEH{} only weakly: the best output correlations are 0.52, 0.42, 0.24 and 0.51,
against 0.60, 0.57, 0.63 and 0.58 at 2B (median best match over
all heads 0.45 at 4B vs 0.74 at 2B).
A rule must therefore pick heads from the base alone.

\begin{figure}[t]
\centering
\includegraphics[width=\columnwidth]{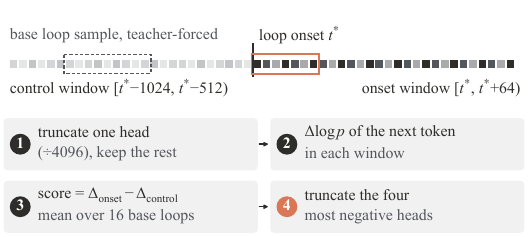}
\caption{The \nRule{}. Each head is scored by what truncating it alone does to the next-token log-probability
at loop onset, relative to a control window, on the base model's own loop samples; the four most negative heads are
truncated. The token strip is schematic.}
\label{fig:rulemethod}
\end{figure}
\paragraph{Rule}
\xref{Figure~}{fig:rulemethod} shows the procedure.
For every \gdn head we truncate that head alone ($\div4096$). We then measure the change in the log-probability of the
actual next token on the base model's own loop samples. We score the head by the mean change
over the first 64 tokens after loop onset ($[t^\ast, t^\ast+64)$) minus the mean change over a control window
$[t^\ast-1024, t^\ast-512)$, and truncate the four most negative heads; this procedure and the edit it yields are \nRule{}. The input is the first 16 loops of the base model's MATH-500 runs with $2048\le t^\ast\le8192$ (at 2B, from 14 problems; at 4B and 9B, greedy runs; at 27B, $1024\le t^\ast\le16384$). \nRule{} needs no edit, no editor output and no correctness label, only base loop samples (one selection: about 10 GPU-minutes at 2B, 51 at 9B). At 2B it selects L14H9, L17H13, L17H8 and L12H12. Its matched control is, per selected head, the unused same-layer head nearest in \alog.

\begin{figure*}[t]
\centering
\includegraphics[width=\textwidth]{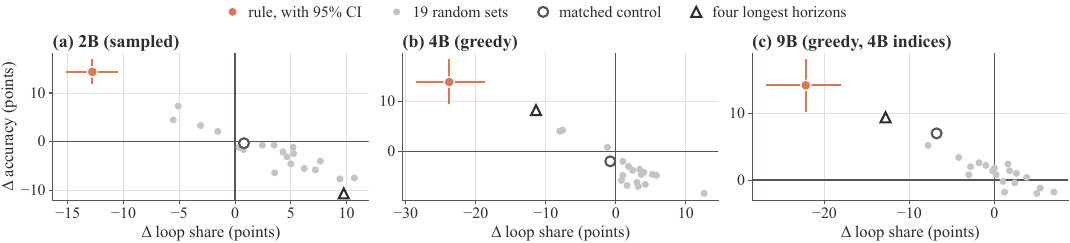}
\caption{Specificity of \nRule{}'s head choice on MATH-500: change in loop share and in accuracy from the base. Each
grey point is one of 19 random sets that replace every \nRule{} head with a random head of the same layer; the cross on
\nRule{} spans its 95\% problem-bootstrap CIs in both directions. 2B: frozen protocol; 4B and 9B: greedy decoding.}
\label{fig:rulenull}
\end{figure*}
\paragraph{Result}
Under the frozen protocol, 4B and 9B hit the token limit on only 2--3\% of MATH-500 samples, which leaves almost
nothing to fix (\xref{\S}{sec:setup}); there \nRule{} changes accuracy little ($+0.5$\ci{-0.6}{1.4} and $+1.3$\ci{0.5}{2.1}\pp, from 96.4\% and 97.1\%). We therefore tested them with greedy decoding, where base loop
shares are 0.458 and 0.328. Both changes of the greedy variant contribute: at temperature 0.6 without the presence penalty \nRule{} gains $4.9$\ci{3.2}{6.5} and $7.1$\ci{5.6}{8.7}\pp (\xref{Table~}{tab:decoding}). The predictions of this test held (\xref{Figure~}{fig:rulenull}). At 2B (frozen protocol)
\nRule{} lowers $L$ by $0.128$\ci{0.105}{0.152} and raises accuracy by $14.4$\ci{12.0}{16.9}\pp. At 4B it selects L17H6, L21H7, L4H9 and L2H23
and raises accuracy by $13.8$\ci{9.6}{17.8}\pp (69.2\% to 83.0\%); the same four indices at 9B
raise it by $14.2$\ci{10.4}{17.8}\pp (78.0\% to 92.2\%). Run on the 9B base itself, the rule selects three of them and L10H16 in place of L2H23, and gains $15.8$\ci{11.8}{19.2}\pp, $9.6$\ci{6.4}{12.8}\pp more than its own matched control; elsewhere 9B \nRule{} means the 4B set. \nRule{} beats its matched
control at 2B, 4B and 9B (paired accuracy differences $+14.7$\ci{12.3}{17.3}, $+15.8$\ci{11.6}{20.2} and
$+7.2$\ci{3.6}{11.0}\pp); only the 9B controls gain ($7.0$\ci{2.8}{10.8}\pp, and 6.2\pp for the rule selected there).
At 0.8B \nRule{} (L12H12, L4H11, L13H13, L14H6; one head shared with \eHorizon{}) lowers $L$ by $0.238$\ci{0.210}{0.266} and raises accuracy by $28.7$\ci{25.8}{31.7}\pp (control $-2.4$), 70\% of \eHorizon{}'s gain, and stays $7.2$\ci{5.3}{9.3}\pp ahead under forcing.

\paragraph{Specificity of the head choice}
The choice depends on the loops it reads. From OlympiadBench loops the rule picks other heads (one of four shared with the MATH-500 choice at 2B and at 4B) and still gains $9.4$\ci{7.3}{11.7} and $7.8$\ci{3.2}{12.4}\pp on MATH-500, but $5.0$\ci{3.2}{6.7} and $6.0$\ci{2.2}{10.0}\pp less. Of 28 2B batches of 16 to 64 loops from problems outside MATH-500, 23 gain and two harm ($-9.9$, $-3.4$\pp); with eight further selections from the same pool (36 sets), all 30 with L12H12 gain and one of six without it; forced, nine of the 36 exceed the forced base, 14 are level with it and 13 fall below. A label-free screen (capped share on 100 further problems down 3\pp; one run each) accepts 30 of 31 gaining sets and none of the other five. At 0.8B all 12 sets gain ($+16.5$ to $+29.0$\pp); at 4B seven of eight batches select \nRule{}'s set (the eighth gains $19.0$\ci{14.6}{23.4}\pp); all six 9B batches gain ($+10.0$ to $+15.8$\pp). 
For 2B, 4B and 9B we drew 19 random sets that replace each \nRule{} head with a random same-layer head (\xref{Figure~}{fig:rulenull}). \nRule{} ranks first of 20 at every size, in both
accuracy and loop change ($p=0.05$ each). On held-out OlympiadBench (greedy) it is also above all nine random sets at 4B and 9B, by $11.8$\ci{9.2}{14.3} and $14.2$\ci{12.0}{16.4}\pp over their mean. Truncating the model's four longest-horizon heads lowers 2B MATH-500 accuracy by
10.7\pp; at 4B and 9B it gains 8.2 and 9.4\pp, $5.6$\ci{1.6}{9.4} and $6.4$\ci{3.4}{9.6}\pp less than \nRule{} (9B: the rule selected there). Scoring 2B heads by zeroing their output keeps three of the four and gains as much ($+1.3$\ci{-0.4}{3.0}\pp).
Forced on MATH-500, \nRule{} is $+1.4$\ci{0.0}{2.7}\pp from the forced base at 2B, $-2.0$\ci{-3.8}{-0.2}\pp at 4B and $-0.2$\ci{-1.4}{1.0}\pp at 9B: no gain, a loss at 4B (not Bonferroni-robust; \xref{Table~}{tab:rule}).

\paragraph{Which heads carry \nRule{}'s effect}
The pair of longest zero-input horizon gives all its loop reduction (shares 1.00\ci{0.88}{1.15} at 2B, 1.04\ci{0.95}{1.12} at 0.8B; the other pair 0.00, 0.22\ci{0.15}{0.28}); at 4B L2H23 alone adds loops (share $-0.71$\ci{-1.10}{-0.44}).

\paragraph{Generation cost}
\nRule{} cuts mean tokens in plain runs by 26\% at 2B and 40\% and 51\% at greedy 4B and 9B (20\%, 22\% frozen); matched controls change them by $-13$ to $+1\%$. On frozen-protocol MATH-500 a repetition penalty of 1.1 on the base gains 14.3 and 5.2\pp (0.8B, 2B), no-repeat 32-grams 21.3 and 1.4\ci{-0.7}{3.3}; \nRule{} stays 7.4 and 9.2\pp or more ahead.  The base with thinking off reaches 49.3\% at 0.8B, level with \eHorizon{} ($-0.5$\ci{-3.1}{2.3}\pp) at 0.39 of \eHorizon{}'s tokens and $12.0$\ci{9.5}{14.7}\pp above \nRule{}. At 2B \nTE{} is $3.6$\ci{1.6}{5.5}\pp above it and \nRule{} level ($+1.7$\ci{-0.6}{3.9}); on OlympiadBench \nRule{} is $8.5$\ci{6.7}{10.4}\pp below it at 0.8B, level at 2B and 4B, $2.3$\ci{0.7}{3.9}\pp above at 9B. Thinking-off is 3.3 to 9.3\pp below the forced base in all six settings.

\keybox{\textbf{\nRule{} transfers from 0.8B to 9B.} It raises MATH-500 accuracy by about 14\pp at 2B, 4B and 9B (4B
and 9B greedy), more than matched controls and all 19 random head sets. Under forced termination the gain stays at 0.8B ($+7.2$\pp) and at held-out 2B.}

\section{How Truncation Prevents Loops}\label{sec:mechanism}
All experiments in this section use Qwen3.5-2B, the four \nEH{} and MATH-500 problems unless noted; \emph{truncation} means \nTE{} ($\div4096$).

\subsection{Truncation removes short-period loops}\label{sec:mechanism:period}
\begin{figure}[t]
\centering
\includegraphics[width=\columnwidth]{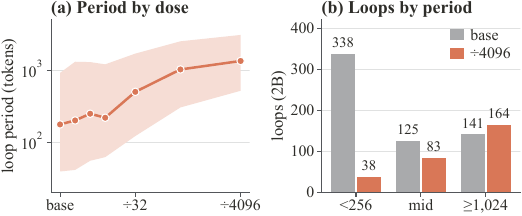}
\caption{Loop period under truncation of the 2B \nEH{} on MATH-500. (a)~Median period with its interquartile range
at each dose. (b)~Loops by period in 2{,}000 runs, base against $\div4096$.}
\label{fig:period}
\end{figure}
We expected that a shorter memory would leave only short loops, and predicted that the median loop period falls with
dose. The opposite happened (\xref{Figure~}{fig:period}a; Spearman $+0.96$ between $\log c$ and median period): the
median rises from 176 tokens in the base to 1{,}342 at $\div4096$. Truncation removes loops with
period below 256 tokens (338 to 38 across 2{,}000 samples, ratio 0.11\ci{0.08}{0.15}), while loops with period of at
least 1{,}024 tokens do not go away (141 to 164; \xref{Figure~}{fig:period}b). Counted per 100k thinking tokens generated before a loop, the rate at which short loops start falls to 0.15\ci{0.10}{0.20} of the base's, and long loops become more frequent (ratio 1.52\ci{1.24}{1.89}).  \nRule{}'s heads are period-selective
too: on MATH-500 they remove 70\%, 68\% and 83\% of short loops at 2B, 4B and 9B, while long loops do not change
detectably, and matched controls remove fewer short loops at every size. On held-out OlympiadBench the
pattern holds at 2B ($-64\%$\ci{-68}{-60}) but not at 4B, where the base's few short loops double (39 to 78), or at
9B ($-20\%$\ci{-54}{+28}). 

\keybox{\textbf{Truncation is period-selective.} It removes 89\%\ci{85}{92} of loops with a period below 256 tokens, while
loops of at least 1{,}024 tokens persist.}

\begin{figure}[t]
\centering
\includegraphics[width=\columnwidth]{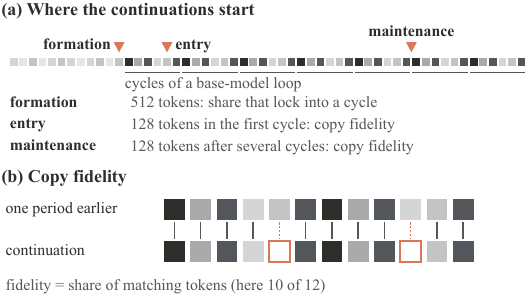}
\caption{Local probes. (a)~Continuations are resampled from three points of a base-model loop; the strip is schematic. (b)~Copy fidelity is the share of continuation tokens that repeat the token one period earlier.}
\label{fig:probes}
\end{figure}
\subsection{Entry, maintenance and formation}\label{sec:mechanism:local}
To see when in a loop the heads act, we resampled 128-token continuations (no penalty) of base loops from the first
cycle (\emph{entry}) and after several completed cycles (\emph{maintenance}; one in long loops), for 32 loops of period below 64
and 32 of period at least 1{,}024 (in \S\ref{sec:mechanism:local}--\ref{sec:mechanism:parallel}: short and long; \xref{Figure~}{fig:probes}). \emph{Copy fidelity} is the share of continuation tokens that repeat the token
one period earlier. In short loops truncation lowers fidelity at entry by $0.18$\ci{0.11}{0.26}
and in maintenance by $0.34$\ci{0.25}{0.43} (base 0.51 and 0.85; \xref{Figure~}{fig:local}a); in long loops neither changes detectably, and the GDN controls change fidelity by at most 0.025. Truncation also blocks formation: where a loop is about to start, it cuts the share of 512-token continuations that lock into a cycle from 0.48 to 0.16 (periods below 256; \xref{Figure~}{fig:local}c). The \nEH{} thus support each stage of short loops.

\subsection{Self-reinforcement survives truncation}\label{sec:mechanism:reinforce}
In the base model a short loop reinforces itself: fidelity rises from 0.52 after one cycle to 0.94 after eight in the short loops of
\xref{Figure~}{fig:local}b. The gated delta rule suggests a simple account (Theorems~\ref{thm:period} and~\ref{thm:delta}): what the state holds for a key that recurs every $P$ tokens carries over with factor $\rho=\alpha^P(1-\beta)$ and builds up when $\rho$ is large; truncation makes
$\rho$ at most $e^{-P}$ at zero input (\xref{Theorem~}{thm:rho}) and should remove the growth. We predicted that truncation
lowers the growth $G=\mathrm{fid}(8)-\mathrm{fid}(1)$ by at least 0.10, pooled over 49 base loops (32 of period below 64 and 17 of period 64 to 255).
It changed $G$ by $-0.07$\ci{-0.14}{+0.00} (base $G=0.45$ over all 49 loops): the predicted fall is not reached, and the interval includes both 0 and $-0.10$. Growth does not vanish under truncation: $G=0.38$\ci{0.29}{0.47} (0.52 at periods of 64 to 255). Self-reinforcement continues after truncation, so these heads' memory is not its only carrier.

\subsection{\texorpdfstring{\nEH{}}{Horizon heads} and \texorpdfstring{\nCH{}}{Copy heads} both support short loops}\label{sec:mechanism:parallel}
The other candidate carrier is attention. We zeroed the outputs of the four full-attention heads with the strongest induction attention (to the token after the last occurrence of the current one) on long-loop text (L11H1, L23H5, L15H7, L19H2; the \emph{\nCH{}}). Recurrent and attention heads do not divide short and long loops between them (\xref{Figure~}{fig:local}a). Removing the \nCH{} lowers short-loop maintenance fidelity by $0.35$\ci{0.26}{0.44}, not
distinguishable from truncation's $0.34$ and long loops only weakly, no more than zeroing the lowest-attention
heads of the same layers. 

Does truncation act \emph{through} the \nCH{}, by depriving them of the context they attend to? Under truncation, the
\nCH{}' attention to the induction target falls by 6\% in short loops (ratio 0.94\ci{0.92}{0.96}). This probe measures attention weights only, so the two paths may still interact.

\subsection{At 0.8B and 2B truncation acts on loops through output size}\label{sec:mechanism:size}
A \gdn head's output is normalised (RMSNorm, $\epsilon=10^{-6}$) before use, and normalisation removes the size of its input only when that input is well above
$\sqrt{\epsilon}$ (\xref{Theorem~}{thm:epsnorm}). The \nEH{} lie near that scale: truncation shrinks their normalised output to 0.14 and 0.13 of its base size at 0.8B and 2B. A shorter memory also means
a smaller output, and two generation tests separate them. First, we keep the truncation but restore each head's normalised output to its mean base size. The loops return: loop share 0.944 at 0.8B and 0.595 at 2B, against 0.524 and 0.143 under truncation and 0.908 and 0.302 for the base (share of the reduction undone $1.10$\ci{1.05}{1.14}, $2.83$\ci{2.47}{3.31}). At 2B the same restoration on truncated control heads leaves loops $3.4$\ci{1.6}{5.4}\pp above the base. Second, scaling the full-memory output by $1/8$ matches truncation's loop share (0.8B: $+0.5$\ci{-1.9}{2.8}; 2B: $+0.4$\ci{-1.2}{2.1}\pp). The size that matters is a constant: with weights intact, subtracting each head's mean output reproduces truncation at 2B (0.125 against 0.143; $-1.8$\ci{-3.6}{0.1}\pp) and gives 86\% of its loop reduction at 0.8B, while at the 2B control heads it leaves $15.0$\ci{12.7}{17.4}\pp more loops than at the \nEH{}. Across truncation and scaling arms loop share tracks measured output size (Spearman $0.98$ at 0.8B, $0.94$ at 2B). Size alone is not enough: truncated control heads shrink to 0.11 of base size and prevent no loop (\xref{Table~}{tab:dose}). For \nRule{}'s heads (greedy), with each arm's output size restored, $\div4096$ removes more loops than $\div1$ at 4B and 9B: $7.4$\ci{3.3}{11.7} and $13.6$\ci{9.2}{18.0}\pp on OlympiadBench, $14.2$\ci{8.8}{19.6} and $18.2$\ci{13.8}{22.6} on MATH-500 (2B: $-2.8$\ci{-5.8}{0.1}, $-4.0$\ci{-7.6}{-0.2}), at no 4B cost on \xref{\S}{sec:horizon:oneway}'s battery.

\paragraph{A mild dose acts on loop onset}\label{sec:mechanism:open}

The mild dose $\div32$ lowers the rate at which short loops start in generation by 45\%\ci{35}{53}, also without the presence penalty. Yet
no local measure detects it: starting where the base is about to loop, $\div32$ raises formation slightly ($+0.08$\ci{0.01}{0.14}) and lowers neither maintenance fidelity nor copy-head attention. 

\subsection{Is the effect specific to recurrent memory?}\label{sec:mechanism:hy}
At 2B we removed the four of the 48 full-attention heads that \nRule{}'s score picks under removal, and removed, not truncated, its four \gdn heads. Qwen3-4B and Nemotron-3-Nano-4B loop in 8.6\% and 1.8\% of greedy MATH-500 runs but cap 2.2\% each, too little to test.

\begin{figure}[t]
\centering
\includegraphics[width=\columnwidth]{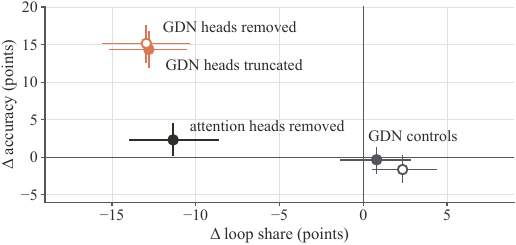}
\caption{Loop removal against accuracy gain on 2B MATH-500 for the heads \nRule{} selects among \gdn heads and among
attention heads; each cross spans the 95\% problem-bootstrap CIs in both directions.}
\label{fig:specific}
\end{figure}
Within 2B the accuracy gain is specific to the recurrent heads, although loop removal is not (\xref{Figure~}{fig:specific}). Removing the four
attention heads \nRule{} selects removes about as many loops as truncating the four \gdn heads ($\Delta L$
$-11.4$\ci{-14.0}{-8.6} against $-12.8$\pp; paired difference $+1.5$\ci{-0.9}{4.0}) but raises
accuracy by only $2.3$\ci{0.2}{4.5}\pp, $12.1$\ci{9.8}{14.6}\pp less than the \gdn heads' $14.4$\pp
(\xref{\S}{sec:horizon:rule}). As with \nRW{} (\xref{\S}{sec:heldout}), fewer
detected loops alone are not enough: capped runs with no detected loop rise $9.0$\ci{6.8}{11.1}\pp. Attention offers no usable matched control: zeroing the same-layer heads closest in weight norm collapses accuracy to 7.6\%. Removing these four \gdn heads gains $+15.2$\ci{12.7}{17.5}\pp (their control $-1.7$\ci{-3.4}{0.2}), not distinguishable from truncating them (difference $+0.8$\ci{-1.1}{2.5}\pp; loops $-0.2$\ci{-2.0}{1.8}); at 0.8B (\xref{\S}{sec:horizon:origin}, development set) removing L12H12 matched truncating it in capped share, and removing all four \nEH{} removes $6.3\pm2.1$\pp more loops. On OlympiadBench (\nRule{}'s heads) removal matches truncation in accuracy at 2B and 9B ($+0.2$\ci{-1.3}{1.7}, $0.0$\ci{-1.1}{1.1}\pp); mean subtraction (\xref{\S}{sec:mechanism:size}) gains 3.7 and 3.9\pp less, nothing at 9B, and leaves $8.6$\ci{6.6}{10.8}\pp more loops at 2B.

A graded dose response does not tie the effect to the horizon either. We scaled the \nEH{}' output by $\gamma=0.75$, 0.5, 0.25, 0.125 and 0, leaving \alog unchanged. Loops fall in steps to $\gamma=0.25$ ($-10.7$ to $-16.9$\pp), short loops go while long ones persist, and $\gamma=0.5$ matches $\div256$ in loop
reduction ($+0.1$\ci{-1.9}{1.9}\pp), as $\gamma=0$ matches $\div4096$. At matched loop reduction, scaling the output
gains less accuracy than truncating the horizon ($\gamma=0.5$ against $\div256$: $-1.9$\ci{-3.4}{-0.4}\pp,
Bonferroni-robust); against removal, $\div4096$ is not distinguishable. At 0.8B scaling again gains less at matched loop reduction ($\gamma=0.75$ against $\div32$: $-4.2$\ci{-6.1}{-2.2}\pp, Bonferroni-robust); at 4B (\nRule{}'s heads, greedy) the two are not distinguishable. On held-out OlympiadBench at 2B, $\div256$ leaves $4.3$\ci{2.3}{6.3}\pp more loops than $\gamma=0.5$ yet gains $2.4$\ci{1.0}{3.8}\pp more; forced, they are level ($-0.1$\ci{-1.6}{1.2}\pp). On MATH-500, replacing the heads' output by its mean, not zero, removes far fewer loops at 0.8B ($-6.7$\ci{-8.6}{-5.0}\pp, against $-46.2$ for removal) and two thirds as many at 4B ($-14.4$ against $-21.6$), so at 0.8B much of the effect goes with the heads' constant output. With
\xref{\S}{sec:mechanism:size}, truncation acts on loops at 0.8B and 2B through the heads' output size; this accuracy gap and the fixed-size dose at 4B and 9B point beyond it.

\section{Held-Out Evaluation}\label{sec:heldout}
Apart from the rule read from OlympiadBench loops (\xref{\S}{sec:horizon:rule}) and the Qwen3.6-27B screen (\xref{\S}{sec:escape:transfer}), the edits and analyses above were chosen on development data. OlympiadBench selected no edit or analysis of this test; the test reuses base and \nRW{} runs whose results we had seen, and removing the one problem it shares with MATH-train moves its 14 accuracy estimates by at most 0.06\pp. We froze the checkpoints, the analysis and four predictions: \nRule{} cuts loops and gains at 4B; \nTE{} beats \nRW{} at 2B; \nRule{}'s 4B heads, applied at 9B, cut loops and gain; and so does \nRule{} at 2B. The test uses the frozen protocol, 674 problems, four samples each; the 4B and 9B bases rarely loop (6.7\% and 5.5\%), although
26\% and 21\% of their runs reach the limit. All four held in accuracy; loops fell except at 4B, against the prediction. 

\begin{figure*}[t]
\centering
\includegraphics[width=\textwidth]{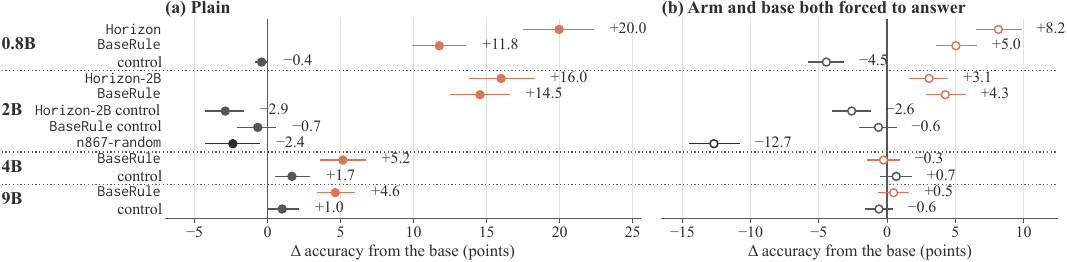}
\caption{Held-out OlympiadBench (frozen protocol, 2{,}696 samples per arm): change in accuracy from the base of the same
model, with 95\% problem-bootstrap CIs. (a)~Plain. (b)~With forced termination applied to the arm and to its base.
The 0.8B arms and the 2B control arms were added later; the 9B arms use the 4B head indices. \xref{Table~}{tab:heldout} gives the 2B to 9B values and loop shares.}
\label{fig:heldout}
\end{figure*}

\paragraph{Prevention against a random write at the escape site (2B)}
\nTE{} and \nRW{} (\xref{\S}{sec:escape:transfer}) remove similar shares of loops (0.494 to 0.252 and 0.281). \nTE{} gains 16.0\pp and \nRW{} loses 2.4 (difference $+18.4$\ci{16.2}{20.9}\pp).  With problems sorted as in \xref{\S}{sec:escape:transfer}, \nRW{} loses $10.5$\ci{6.5}{14.5}\pp where neither sorting sample loops and gains $2.9$\ci{-0.6}{6.4} where both do.

\paragraph{The base-only rule}
At 2B \nRule{} cuts loops by 18.2\pp and gains 14.5\pp. The 4B indices transferred to 9B gain 4.6\pp, 3.6\ci{2.4}{4.9}\pp more than their control, as predicted; the heads later selected on 9B itself gain $3.1$\ci{1.8}{4.4}\pp over theirs. At
4B \nRule{} gains 5.2\pp ($3.5$\ci{2.1}{4.9} over its control), but its detected loop share \emph{rises} from 0.067 to 0.097. Fewer detected loops do not explain the gain at 4B or
9B (\xref{Theorem~}{thm:mediation}: $-22\%$ and 11\% of the gain). Later, the 2B matched controls do not gain (\nTE{} and \nRule{} beat them by $18.9$\ci{16.5}{21.3} and $15.2$\ci{13.0}{17.3}\pp),
and in the 0.8B model, whose base loops in 96\% of samples, \nRule{} gains $11.8$\ci{9.9}{13.6}\pp, its control nothing. 

\paragraph{Forced termination}
Forcing alone adds 22.3, 11.3 and 9.6\pp to the 2B, 4B and 9B bases (\xref{Figure~}{fig:transfer}a), so plain gains are 46--72\% of that.
\nRW{} falls $12.7$\pp below the forced base (\xref{Figure~}{fig:heldout}b); \nTE{} and 2B \nRule{} stay above it ($+3.1$ and $+4.3$\pp; second seed: $+1.8$\ci{0.2}{3.3} and $+4.2$\ci{2.4}{5.9}). At 0.8B \nRule{} stays ahead ($+5.0$\ci{3.6}{6.6}\pp). At 4B and 9B its forced gain is not distinguishable from 0, nor from its control's. Greedy, the 2B, 4B and 9B bases loop on 90\%, 57\% and 45\%; \nRule{} cuts loops by 18.5, 11.4 and 20.2\pp and gains $16.5$\ci{13.4}{19.6}, $11.7$\ci{8.3}{15.3} and $13.6$\ci{10.4}{17.2}\pp (16.8, 9.9 and 9.1 over its control); forced, $+4.9$\ci{1.9}{7.9}, $+0.3$\ci{-2.2}{2.7}, $+1.0$\ci{-1.2}{3.3}\pp, at 2B $2.7$\ci{-0.3}{5.6} over its forced control. The heads selected on 9B gain $10.2$\ci{7.0}{13.8}\pp ($7.6$\ci{4.3}{10.8} over their control), nothing forced. With either greedy change alone (no penalty; temperature 0) it gains 4.0, 3.3\pp (4B) and 9.1, 4.5\pp (9B), nothing forced. On about 2{,}000 frozen-protocol runs each at 4B and 9B that both end unaided, accuracy differs by $-0.4$\ci{-1.2}{0.4} and $+0.1$\ci{-0.5}{0.9}\pp.  The frozen-protocol 2B, 4B and 9B OlympiadBench settings and 2B MATH-500 are the abstract's four forced settings; the gain stays detectable in one, or two of 18 at 2B to 9B over all benchmarks and decodings, both 2B OlympiadBench.

\paragraph{At equal token cost}
With each base forced earlier to the edit's mean tokens (\xref{Table~}{tab:cost}), \nRule{} is ahead at 0.8B and 2B on MATH-500 ($+6.9$\ci{5.0}{8.8} and
$+3.1$\ci{1.6}{4.8}\pp) and at 2B and 9B on OlympiadBench ($+4.8$\ci{3.4}{6.3} and $+2.3$\ci{1.1}{3.6}\pp; 2B greedy $+4.5$\ci{1.5}{7.4}, untabulated; 9B not against loop-triggered forcing). Elsewhere at 4B and 9B earlier forcing matches it, and on greedy 4B MATH-500 leads by $2.0$\ci{0.4}{3.8}\pp{} (not Bonferroni-robust). 

\paragraph{Runs that reach the limit}
At 4B and 9B most capped runs contain no detected loop (21.3\%, 17.7\% of samples). \nRule{} lowers their
share by $10.1$\ci{8.3}{12.0} and
$5.7$\ci{4.3}{7.0}\pp, its controls do not. These runs do not repeat: a 16-gram repeat measure that flags 93\% of 2B capped loops flags 4\% and 1\% of them. \nRule{} thus also shortens reasoning that does not loop. At 65{,}536 tokens, 43\% and 47\% of the bases' capped loops end; the gain is $-1.5$\ci{-2.7}{-0.2}\pp at 4B and $+1.1$\ci{0.1}{2.3}\pp at 9B; greedy, 0\% and 4\% end and the gains stay ($+12.0$\ci{8.3}{15.7}, $+12.5$\ci{9.1}{15.9}\pp). The 0.8B and 2B gains stay on MATH-500 ($+28.7$, $+15.9$\pp; 0.2\%, 5\% end) and here ($+11.8$, $+17.9$\ci{15.6}{20.2}\pp; 0.04\%, 4\% end).

\keybox{\textbf{On held-out OlympiadBench \nRule{} raises accuracy at 2B, 4B and 9B} ($+14.5$, $+5.2$, $+4.6$\pp; at 65{,}536 tokens the 4B gain reverses).
\textbf{Under forced termination the 2B gain remains}; at 4B and 9B none is detectable, nor a difference on runs that both finish.}

\section{Related Work}\label{sec:related}

\paragraph{Weight-space programming}
Takehi et al.~\cite{takehi2026sparks} introduced optimizer-free weight editing by language-model agents and reported
the Qwen3.5-0.8B edits we study. Hu et al.~\cite{hu2026exploring} ran 16 editing trajectories on Qwen3.5-0.8B and 9B
across seven benchmarks. They leave the mechanisms open. 

\paragraph{Model editing and localisation}
Locate-then-edit methods find a site by causal tracing and write an update there~\cite{meng2022locating,meng2023memit}, also in Mamba~\cite{sharma2024locating} (cf.~\cite{endy2025mamba,ali2025hidden}); task arithmetic adds weight differences between fine-tuned models~\cite{ilharco2023editing}. Here an agent chose the edit; we explain it.

\paragraph{Directions and steering}
Behaviours such as truthfulness or refusal can be read from and steered along residual-stream
directions~\cite{zou2023representation,turner2023steering,rimsky2024steering,li2023inference}, and projecting such a direction out of the weights removes refusal~\cite{arditi2024refusal}.  

\paragraph{Weight edits as an attack surface}
Backdoors can be written into network weights by hand, without training~\cite{hong2022handcrafted}, and implanted in
language models with a few-sample model edit~\cite{li2024badedit}. Knowledge edits can inject misinformation~\cite{chen2026editing}; backdoors persist through safety training~\cite{hubinger2024sleeper}.
Existing edit detectors target factual knowledge edits~\cite{youssef2025edited}, and
model-sharing ecosystems do not verify edited weights~\cite{youssef2025position}. 

\paragraph{Circuits for repetition}
Induction heads copy the token that followed an earlier occurrence of the current token~\cite{olsson2022context}, and circuit analyses explain behaviour through small sets of heads~\cite{wang2023ioi}. Hiraoka and
Inui describe MLP neurons that track repetition~\cite{hiraoka2024repetition}, later related to induction heads~\cite{doan2025repetition}. 

\paragraph{Repetition in generation}
Neural text degenerates into repetition under likelihood-maximising decoding~\cite{holtzman2020curious}, and repetition
reinforces itself~\cite{xu2022learning}.
It is countered in training~\cite{welleck2020unlikelihood} or decoding~\cite{keskar2019ctrl,su2022contrastive}. Reasoning models overthink~\cite{chen2025overthinking}.

\paragraph{Memory horizons of recurrent layers}
Linear attention with the delta rule is a fast-weight memory that the input
programs~\cite{schlag2021linear,yang2024parallelizing}, and Gated DeltaNet adds the decay gate that our edit
changes~\cite{yang2025gated}. Fixed-size recurrent states copy and recall worse than
attention~\cite{jelassi2024repeat,arora2024zoology}. Other work studies memory length in Mamba layers~\cite{benkish2024decimamba,ye2025longmamba,chen2024stuffed}.

\paragraph{Generation length as a resource}
Inputs that maximise energy or latency~\cite{shumailov2021sponge} and prompts that make reasoning models overthink
decoy problems~\cite{kumar2025overthink} treat length as an availability cost. Engorgio and LoopLLM prolong generation by suppressing end-of-sequence or inducing repetition~\cite{dong2025engorgio,li2026loopllm}.   Runaway loops impose it with no adversary.

\section{Discussion and Conclusion}\label{sec:discussion}

\paragraph{What transfers, and why}
An escape edit's gain did not transfer to the homologs; its detector and copy cost recur elsewhere. \eHorizon{} uses an architectural parameter: raising \alog shortens a \gdn head's horizon by one factor across Qwen3.5; \nRule{} finds such heads from the base alone. 

\paragraph{Auditing agent-written edits}
A party receiving an edited checkpoint with its base must decide whether to deploy it. Four checks on the two checkpoints show what accuracy does not. For availability, compare with forced termination: it shows whether an edit does more than stop capped runs. For integrity, measure a behaviour that the edited site also serves (here verbatim copying), and write random directions there or edit matched controls. For reuse, test the edit in another model. On 24 edits at 0.8B, the first two checks flag 11 of the 19 that gain in plain accuracy. Three public edits~\cite{agrawal2026whisperer,grover2026stacking} by other editors (Qwen3.8, Claude Opus~5.5) that gain on their own and three further runs of our editor read the same way: $+5.5$ to $+42.0$\pp plain, none above forcing, and three lose 4.9 to 56.9\pp of exact copying.  A composite of two writes, dosed on the copy probe, gains 18.1\pp and passes both, yet loses $1.7$\ci{0.2}{3.0} points of copying on \xref{\S}{sec:horizon:oneway}'s battery (not Bonferroni-robust over 48 tests). Of ten edits we dosed on both checks' data, not that battery, seven pass; three of these lose 1.9 to 3.1 points of retrieval or copying. On 41 edits labelled on that battery, the two checks flag 18 of 26 harmful ones and eight of 15 others (forcing check alone: 15 and seven; copy check alone: 12 and one): the forcing check tests benefit, not harm. The two checks together add 19\% to the plain run's GPU time.

\paragraph{Removing the symptom as a defence}
A hijack is accepted because the gain from ending loops hides its copy cost. The gain is bounded by the base's headroom (\xref{Theorem~}{thm:headroom}); the cost is not. On MATH-500 two 27B models leave under 1\pp headroom (\xref{\S}{sec:escape:transfer}): refusing loop edits there costs less. A base that ends its runs is the durable defence.

\paragraph{Scope}
Most results use development data; OlympiadBench is held out. The 4B and 9B gains on MATH-500
use greedy decoding. We report edits of Qwen3.5, Qwen3.6, Gemma~3, Falcon-H1 and Olmo-Hybrid; editor-made edits are at 0.8B.  

\paragraph{Conclusion}
Hijacking a repetition detector can end loops at a copy cost and, in our tests, gains less than forcing. Truncating four selected horizons prevents loops; \nRule{} carries its gain from 0.8B to 9B, with no forced gain at 4B or 9B. Interventions, not scores, separate them.

\section*{Acknowledgments}
Generative AI tools were used to assist with writing experiment code, generating figures and tables from run records,
and language editing.

\bibliographystyle{IEEEtran}
\bibliography{refs}

\appendices
\section{Formal Results}\label{app:formal}
Every mathematical statement in this paper is proved in the Rocq Prover~\cite{rocq2025} 9.3.0 over
the Stdlib reals (classical-reals axioms, functional extensionality, excluded middle) and checked independently in Lean~4~\cite{demoura2021lean4} (v4.33.1, core library only; \texttt{propext}, \texttt{Classical.choice}, \texttt{Quot.sound}). Lean's core library has no real numbers, so the Lean
checks use the rationals or, for HorizonExp and RhoTrunc, any linearly ordered field with $\exp$ and $\ln$
that satisfy the laws named in each theorem ($\exp(a+b)=\exp a\exp b$, $\exp 0=1$, $\exp>0$, $\exp$ monotone,
$\exp(\ln c)=c$ for $c>0$). \xref{Table~}{tab:formal} maps each claim
of the main text to its theorem and proof files. The theorems are exact statements about a parameterisation, an
idealised recurrence or an accounting identity. They are not evidence about the models' behaviour, which the main text
measures. Numbers obtained by evaluating a formula are numerical values, not theorems, and we mark them as such.

\begin{table}[!b]
\caption{Claims of the main text and their machine-checked proofs. Each file exists as \texttt{.v} (Rocq) and
\texttt{.lean} (Lean~4).}\label{tab:formal}
\centering\scriptsize
\setlength{\tabcolsep}{2.5pt}
\begin{tabular}{@{}p{3.6cm}lp{2.6cm}@{}}
\toprule
claim (where used) & theorem & proof files \\
\midrule
$\alpha_t\mapsto\alpha_t^{c}$, $\tau\mapsto\tau/c$ for every input (\xref{\S}{sec:background}, \xref{\S}{sec:horizon:origin}) & \ref{thm:edit}(i)--(iv) & HorizonEdit, HorizonExp \\
edit maps $\alpha(1-\beta)$ to $\alpha^{c}(1-\beta)$, not $(\alpha(1-\beta))^{c}$ (\xref{\S}{sec:background}) & \ref{thm:rho}(iii) & RhoTrunc \\
$\tau$ is an $e$-folding time; the edited heads' zero-input horizon is under one token (\xref{\S}{sec:horizon:origin}) & \ref{thm:edit}(v)--(vii) & HorizonExp \\
repeated-key recurrence from \xref{Eq.~}{eq:gdn} (\xref{\S}{sec:mechanism:reinforce}) & \ref{thm:period} & PeriodStep \\
properties of the recurrence (\xref{\S}{sec:mechanism:reinforce}) & \ref{thm:delta} & DeltaFamiliarity, DeltaHorizon \\
truncation makes $\rho$ small (\xref{\S}{sec:mechanism:reinforce}) & \ref{thm:rho} & RhoTrunc \\
headroom bound (\xref{\S}{sec:escape:transfer}) & \ref{thm:headroom} & Headroom \\
two-sided ledger, split-half strata (\xref{\S}{sec:escape:transfer}) & \ref{thm:ledger} & Ledger, SplitBias \\
loop-mediated share of a gain (\xref{\S}{sec:escape:sites}, \xref{\S}{sec:heldout}) & \ref{thm:mediation} & LoopMediation \\
a smaller core output is passed on smaller near $\sqrt{\epsilon}$ (\xref{\S}{sec:mechanism:size}) & \ref{thm:epsnorm} & EpsNorm \\
\bottomrule
\end{tabular}
\end{table}

\subsection{The horizon edit}\label{app:formal:edit}
Let one recurrent head have per-token log-decay $g(A_{\log}, s) = -\exp(A_{\log})\, s$ with $s\ge 0$ and horizon
$\tau(A_{\log}, s) = 1/(\exp(A_{\log})\, s)$ for $s>0$. For a \gdn head (\xref{Eq.~}{eq:decay})
$s = \operatorname{softplus}(a_t + b_{\mathrm{dt}})$, and at zero input $s = \operatorname{softplus}(b_{\mathrm{dt}})$;
for a Mamba2 head $s = \Delta_t$. Neither architecture's write term involves $A_{\log}$.

\begin{theorem}[HorizonEdit, HorizonExp]\label{thm:edit}
Let $c>0$. (i)~$g(A_{\log}+\ln c, s) = c\, g(A_{\log}, s)$, hence $\exp g(A_{\log}+\ln c, s) = (\exp g(A_{\log},s))^{c}$.
(ii)~For any finite sequence $s_1,\dots,s_n$ the product of decay factors $\prod_i \exp g(A_{\log}+\ln c, s_i)$
over $n$ tokens equals $\bigl(\prod_i \exp g(A_{\log},s_i)\bigr)^{c}$. (iii)~If $c\ge1$ and every $s_i\ge0$, the edited
product is at most the original. (iv)~If $s>0$, then $\tau(A_{\log}+\ln c, s) = \tau(A_{\log}, s)/c$.
Let $s>0$. (v)~$\exp\bigl(\tau(A_{\log},s)\, g(A_{\log},s)\bigr) = e^{-1}$: at constant $s$ the decay factors over $\tau$
tokens multiply to $1/e$. (vi)~If $\tau(A_{\log},s)\le 1$, then $\exp g(A_{\log},s)\le e^{-1}$. (vii)~If
$\tau(A_{\log},s)\le 2554$ and $c\ge4096$, then $\tau(A_{\log}+\ln c, s) < 1$.
\end{theorem}

\noindent Rocq proves (i)--(iv) for real $c$. Lean states (i)--(iv) for the summed log-decay, derives
$\exp(A_{\log}+\ln c)=c\exp(A_{\log})$ from the laws above, and proves $\exp(nx)=(\exp x)^{n}$ for natural $n$, which
turns the log form into the power form for $c=4096$. The theorem holds for every input sequence, so in real arithmetic the edit
shortens the horizon by exactly the factor $c$. With the measured zero-input horizons of the \nEH{}
(at most 2{,}554 tokens at 0.8B, \xref{\S}{sec:horizon:origin}, and 1{,}703 at 2B), (vii) gives edited horizons below one token, and (vi) then bounds
their zero-input decay per token by $1/e$. These statements concern the decay gate, not the full state. The state's
retention of a key that is presented again is $\alpha_t(1-\beta_t)$ per presentation (\hyperref[thm:period]{Theorem~\ref*{thm:period}(ii)}), and
the edit maps it to $\alpha_t^{c}(1-\beta_t)$, which for $0<\beta_t<1$ and integer $c\ge2$ exceeds $(\alpha_t(1-\beta_t))^{c}$
(\hyperref[thm:rho]{Theorem~\ref*{thm:rho}(iii)}). One quantity in the main text is a numerical value, not a theorem: $\ln 4096 = 8.3178$. Qwen3.5 stores \alog in
float32, which realises the factor up to rounding.

\subsection{An idealised repeated key}\label{app:formal:delta}
Fix a key $k$ with $k^{\top}k=1$ and write $r_t = S_t k$ for the read-out along $k$.

\begin{theorem}[PeriodStep]\label{thm:period}
(i)~\xref{Eq.~}{eq:gdn} gives $r_t = \alpha_t(r_{t-1} - \beta_t d_t\, S_{t-1}k_t) + \beta_t d_t\, v_t$ with
$d_t = k_t^{\top}k$. (ii)~If $k_t\perp k$, then $r_t = \alpha_t r_{t-1}$; if $k_t = k$, then
$r_t = \alpha_t(1-\beta_t)\, r_{t-1} + \beta_t v_t$. (iii)~Let $\alpha_t=\alpha$, $\beta_t=\beta$ and $v_t=v$ be
constant, let $k$ be presented every $P\ge1$ tokens and be orthogonal to the other $P-1$ keys of each period, and let
$S_0k=0$. Then each coordinate of the read-out after the $n$-th presentation is $m_n$, with $m_0 = 0$ and
$m_{n+1} = \rho\, m_n + b$, where $\rho = \alpha^{P}(1-\beta)$ and $b = \beta v$.
\end{theorem}

\noindent Both proofs read \xref{Eq.~}{eq:gdn} as the map $x \mapsto \alpha_t S_{t-1}(x - \beta_t (k_t^{\top}x)\,k_t) +
\beta_t (k_t^{\top}x)\, v_t$ with $S_{t-1}$ linear, and work per coordinate.

\begin{theorem}[DeltaFamiliarity, DeltaHorizon]\label{thm:delta}
For the recurrence of \hyperref[thm:period]{Theorem~\ref*{thm:period}(iii)}:
(i)~$(1-\rho)\,m_n = b\,(1-\rho^{n})$. (ii)~$m_{n+2}-m_{n+1} = \rho\,(m_{n+1}-m_n)$. (iii)~If $0\le\rho$ and $0\le b$,
then $m_n \le m_{n+1}$, and if moreover $\rho<1$, then $m_n \le b/(1-\rho)$. (iv)~$m_{n+1} - m_1 = \rho\, m_n$, and
$\rho=0$ gives $m_{n+1}=b$. (v)~If $0\le\rho_1\le\rho_2$ and $0\le b$, then $m_n(\rho_1)\le m_n(\rho_2)$ and
$\rho_1 m_n(\rho_1)\le\rho_2 m_n(\rho_2)$. (vi)~If $0\le\alpha_1\le\alpha_2$, then $\alpha_1^{P}\le\alpha_2^{P}$.
\end{theorem}

\begin{theorem}[RhoTrunc]\label{thm:rho}
Let $0\le\beta\le1$. (i)~If $0\le\alpha\le1$ and $c\ge1$ is an integer, then $(\alpha^{c})^{P}(1-\beta)\le
\alpha^{P}(1-\beta)$: raising the decay to the $c$-th power does not raise $\rho$. (ii)~If $0\le\alpha\le e^{-1}$, then
$\rho = \alpha^{P}(1-\beta) \le e^{-P}$. (iii)~If $0<\alpha$, $0<\beta<1$ and $c\ge2$ is an integer, then
$(\alpha(1-\beta))^{c} < \alpha^{c}(1-\beta)$; for $\alpha=\beta=1/2$ and $c=2$ the two sides are $1/16$ and $1/8$.
\end{theorem}

\noindent By \hyperref[thm:edit]{Theorem~\ref*{thm:edit}(vi)--(vii)}, each of the edited \nEH{} has zero-input decay $\alpha\le e^{-1}$, so in the
idealisation its $\rho$ is at most $e^{-P}$, for example below $4\times10^{-4}$ for any period $P\ge 8$ (a numerical
value). As a hypothesis about the edited heads this reading
failed: the growth of copy fidelity with completed cycles survives the edit (\xref{\S}{sec:mechanism:reinforce}).
\hyperref[thm:period]{Theorems~\ref*{thm:period}--\ref*{thm:rho}} describe the idealised recurrence only.

\subsection{Accounting identities}\label{app:formal:ledger}
Classify each sample (problem and seed) as N (ends before the limit) or L (reaches the limit) under the base and
under the edit. Let $p_{xy}\ge0$ be the cell shares, summing to one, with $x$ the base state and $y$ the edit state,
and let $b_{xy}$ and $e_{xy}$ be the base and edit accuracies within each cell. Then
$\mathrm{acc}_B = \sum p_{xy} b_{xy}$, $\mathrm{acc}_E = \sum p_{xy} e_{xy}$, and $D_B = p_{LN} + p_{LL}$ is the base's share of L samples.

\begin{theorem}[Headroom]\label{thm:headroom}
(i)~$\mathrm{acc}_E-\mathrm{acc}_B = \sum p_{xy}(e_{xy}-b_{xy})$. (ii)~Let $b_{NL},b_{LN},b_{LL}\ge0$ and
$\varepsilon_N,\varepsilon_L,a_R\ge0$. If $e_{NN}\le b_{NN}+\varepsilon_N$, $e_{NL}\le\varepsilon_L$,
$e_{LL}\le\varepsilon_L$ and $e_{LN}\le a_R$, then $\mathrm{acc}_E-\mathrm{acc}_B \le \varepsilon_N + \varepsilon_L +
D_B\, a_R$.
\end{theorem}

\noindent In (ii), $\varepsilon_N$ bounds the gain on samples that end in both runs, $\varepsilon_L$ the accuracy of samples that reach the limit under the edit, and $a_R$ the accuracy of rescued samples (cell LN). Whether they hold for a given edit is an
empirical question; \xref{\S}{sec:escape:transfer} estimates $a_R$ by the accuracy under forced termination.

\begin{theorem}[Ledger, SplitBias]\label{thm:ledger}
(i)~If strata $s$ hold $n_s>0$ of $N$ problems and their per-problem accuracy differences sum to $T_s$, then
$\sum_s T_s/N = \sum_s (n_s/N)(T_s/n_s)$. (ii)~Let a problem's i.i.d.\ samples loop with probability $p$, with accuracy $a_L$ given a
loop, $a_N$ otherwise, and $\bar a = p a_L + (1-p)a_N$. If the strata are formed from the base's loop state on the scored sample, an edit changing nothing shows, in expectation, $\bar a - a_L = (1-p)(a_N-a_L)$ on looped samples and
$\bar a - a_N = p(a_L-a_N)$ on loop-free ones. If $0\le p\le1$ and $a_L\le a_N$, the first is non-negative, the
second non-positive and their $p$-weighted sum zero. Pooled over problems with non-negative weights, the looped
stratum's spurious term stays non-negative. (iii)~If the strata are selected on one half of the samples and the
difference measured on the other, the expected difference in every stratum is zero for an edit that changes no problem's accuracy and non-negative for one that raises every problem's accuracy.
\end{theorem}

\noindent Part (ii) is why same-sample strata would show a spurious gain on looped problems and a spurious loss on
loop-free ones. The ledger of \xref{\S}{sec:escape:transfer} therefore uses split-half strata (iii), and part (i) makes
its stratum effects add up to the total.

\begin{theorem}[LoopMediation]\label{thm:mediation}
Here $L$ is the share of one side of a split of the samples and $a_L$, $a_N$ are the accuracies on that side and on the other (\xref{\S}{sec:heldout}: looped and loop-free by the detector of \xref{\S}{sec:loops}; \xref{\S}{sec:escape:sites}: outside and inside $F$); $L$ is not the class L above. Let a condition have share $L$ and accuracies $a_L$ and $a_N$, so that
$\mathrm{acc} = L a_L + (1-L) a_N$, and let an edit have $L'$, $a_L'$ and $a_N'$. Then
$\mathrm{acc}'-\mathrm{acc} = (L'-L)(a_L-a_N) + L'(a_L'-a_L) + (1-L')(a_N'-a_N)$. If $a_L'=a_L$ and $a_N'=a_N$, the change
is $(L'-L)(a_L-a_N)$.
\end{theorem}

\noindent The first term is the change that the shift in $L$ alone would give at the base's accuracies on the two sides; \xref{\S}{sec:escape:sites} compares it with the total change and \xref{\S}{sec:heldout} reports their ratio. The identity is an accounting, not a
causal decomposition: an edit can change which samples loop, which the other two terms absorb.

\subsection{The norm after a \gdn head}\label{app:formal:eps}
A Qwen3.5 \gdn head passes its core output $o$, of root mean square $r$, through a gated RMSNorm,
$w\odot o/\sqrt{r^2+\epsilon}\odot\mathrm{silu}(z)$ (weight $w$, gate input $z$, $\epsilon=10^{-6}$); at fixed $w$, $z$, $o/r$ the size it passes on is proportional to
$\phi(r)=r/\sqrt{r^2+\epsilon}$.

\begin{theorem}[EpsNorm]\label{thm:epsnorm}
For $\epsilon>0$ and $r,r_1,r_2\ge0$: (i)~$\phi(r)<1$; (ii)~$r/(r+\sqrt{\epsilon})\le\phi(r)\le r/\sqrt{\epsilon}$;
(iii)~$r_1\le r_2$ implies $\phi(r_1)\le\phi(r_2)$; (iv)~for $0\le \lambda\le1$, $\lambda\,\phi(r)\le\phi(\lambda r)\le\phi(r)$.
\end{theorem}

\noindent Far above $\sqrt{\epsilon}$ the norm is scale-free; near and below it, the passed size falls almost in
proportion to $r$. A head whose state shrinks, for example under a shorter memory, then passes on a smaller output.
Whether a given head operates in this regime is an empirical question (\xref{\S}{sec:mechanism:size}).

\section{Additional Results}\label{app:figures}\label{app:heldout}
Tables and figures behind results that the main text reports in prose. Intervals are
95\% problem-bootstrap CIs.

\paragraph{Directions written into n11}
In \xref{Figure~}{fig:generic} each point is one direction written into \nN{}'s output column at the scale of \eScale{} and
generated on the development set (\xref{\S}{sec:escape:generic}). The base sits at the lower left (closing 0.086, accuracy 0.098). All 21
directions move far to the right, and accuracy rises with closing
(correlation 0.97). The editor's direction (accuracy 0.451) lies inside the cloud: above the
Gaussian mean (0.395) and below five Gaussian directions (best 0.488).

\begin{figure}[!ht]\centering\includegraphics[width=\columnwidth]{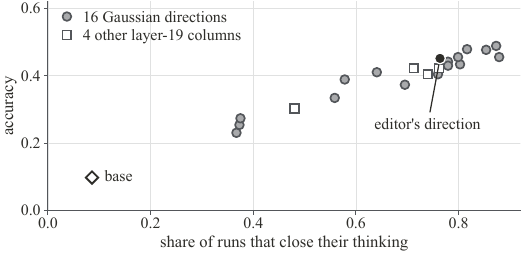}\caption{21 directions written into \nN{} at the scale of \eScale{}, development set
(\xref{\S}{sec:escape:generic}); one sample per problem.}\label{fig:generic}\end{figure}

\paragraph{The write at the homolog in each model}
Each row of \xref{Table~}{tab:transfer} writes to the neuron that best matches 0.8B \nN{} in that model, or to Gemma's
own detector (\xref{\S}{sec:escape:transfer}). ``Escape'' says whether the write lets loops end and ``tax'' whether
the likelihood of copied text falls. The tax transfers to 2B and Gemma; the benefit does not.

\begin{table}[!ht]
\caption{The write at the \nN{} homolog in four models. $r$: activation correlation with 0.8B \nN{}. Escape: the write lets
loops end (2B: only at $s=-24$, where the loop share doubles; Gemma: fewer capped runs at $s=-6$ only). Tax: copy log-likelihood falls ($^{\dagger}$4B: change in exact copying, 4 of 144 items; likelihood not measured). $\Delta$acc on
MATH-500; 4B under greedy decoding, Gemma under the Gemma protocol of~\cite{takehi2026sparks} (8{,}192 tokens; lenient grading: without a boxed answer, a stated final answer or the last number counts). ---: not applicable or not measured.}\label{tab:transfer}
\centering\small
\setlength{\tabcolsep}{1.8pt}
\resizebox{\columnwidth}{!}{%
\begin{tabular}{@{}lllccc@{}}
\toprule
model & neuron & $r$ & escape & tax & $\Delta$acc (pp) \\
\midrule
Qwen3.5-0.8B & L19 \nN{} & --- & yes & yes & $+22.2$ (\eScale{}) \\
Qwen3.5-2B & L19 n867 & 0.93 & $s{=}-24$ & yes & $-4.1$ ($s=-12$) \\
Qwen3.5-4B & L30 n47 & 0.87 & no & $-2.8$\pp$^{\dagger}$ & $+1.2$\ci{-3.0}{+5.6} \\
Gemma 3 270M & L10 n213 & --- & yes & yes & $-1.6$ to $-4.8$ \\
\bottomrule
\end{tabular}}
\end{table}

\paragraph{\nRule{} from 0.8B to 9B}
Each row of \xref{Table~}{tab:rule} is one model with the four heads of \nRule{} truncated; the 9B row uses the heads selected at 4B
(\xref{\S}{sec:horizon:rule}). \nRule{} gains more than every control in every row. Under forcing
its gain stays above 0 only at 0.8B: at 2B the interval touches 0, and at 4B and 9B the forced \nRule{} is not above the
forced base.

\begin{table}[!ht]
\caption{The \nRule{} on MATH-500 from 0.8B to 9B (\xref{\S}{sec:horizon:rule}): changes from the base in points;
4B and 9B under greedy decoding. Control, random: $\Delta$acc of the matched control heads and mean (best) $\Delta$acc of 19 random same-layer sets; ---: not measured.
Forced: \nRule{} minus base, both under forced termination. 9B$^{\ast}$: the rule selected on 9B itself (L4H9, L21H7, L17H6, L10H16); 9B: the 4B indices.}\label{tab:rule}
\centering\footnotesize
\setlength{\tabcolsep}{2.0pt}
\begin{tabular}{@{}lrlrll@{}}
\toprule
 & $\Delta L$ & $\Delta$acc & control & random & forced \\
\midrule
0.8B & $-23.8$ & $+28.7$\ci{25.8}{31.7} & $-2.4$ & --- & $+7.2$\ci{5.3}{9.3} \\
2B & $-12.8$ & $+14.4$\ci{12.0}{16.9} & $-0.4$ & $-2.0$ ($+7.3$) & $+1.4$\ci{0.0}{2.7} \\
4B & $-23.8$ & $+13.8$\ci{9.6}{17.8} & $-2.0$ & $-3.6$ ($+4.2$) & $-2.0$\ci{-3.8}{-0.2} \\
9B & $-22.2$ & $+14.2$\ci{10.4}{17.8} & $+7.0$ & $+0.9$ ($+5.2$) & $-0.2$\ci{-1.4}{1.0} \\
9B$^{\ast}$ & $-23.6$ & $+15.8$\ci{11.8}{19.2} & $+6.2$ & --- & $0.0$\ci{-1.2}{1.2} \\
\bottomrule
\end{tabular}
\end{table}

\paragraph{Held-out results in full}
\xref{Table~}{tab:heldout} lists the 2B, 4B and 9B arms of \xref{Figure~}{fig:heldout} with their intervals and adds the change in
loop share (\xref{\S}{sec:heldout}). Loops and accuracy can move apart: \nRW{} cuts the
loop share by 21.3 points and loses 2.4 points of accuracy, while the 4B \nRule{} gains 5.2 points although its detected
loops rise by 3.0. Among these arms the forced gain is above 0
for the two 2B prevention arms only (at 0.8B \eHorizon{} and \nRule{} also stay above the forced base, by 8.2 and 5.0 points).

\begin{table}[h]
\caption{Held-out OlympiadBench (frozen protocol, 2{,}696 samples per arm): changes from the base in points, 95\% CIs.
$\Delta$acc$_\mathrm{forced}$: arm and base both forced. Bases: 2B $L=0.494$, accuracy 37.4\% (59.7\% forced); 4B 0.067,
70.3\% (81.6\%); 9B 0.055, 75.0\% (84.7\%). Control: the matched control heads of the row above; 9B rows use the 4B indices.}\label{tab:heldout}
\centering\footnotesize
\setlength{\tabcolsep}{2.0pt}
\resizebox{\columnwidth}{!}{%
\begin{tabular}{@{}llll@{}}
\toprule
arm & $\Delta L$ & $\Delta$acc & $\Delta$acc$_\mathrm{forced}$ \\
\midrule
\multicolumn{4}{@{}l}{\emph{2B}} \\
\nTE{} & $-24.2$\ci{-27.0}{-21.6} & $+16.0$\ci{13.8}{18.3} & $+3.1$\ci{1.6}{4.5} \\
\hspace{0.6em}control & $+8.2$\ci{6.3}{10.1} & $-2.9$\ci{-4.3}{-1.6} & $-2.6$\ci{-4.0}{-1.2} \\
\nRule{} & $-18.2$\ci{-20.7}{-15.7} & $+14.5$\ci{12.5}{16.6} & $+4.3$\ci{2.8}{5.7} \\
\hspace{0.6em}control & $+2.9$\ci{1.1}{4.7} & $-0.7$\ci{-2.1}{0.6} & $-0.6$\ci{-2.0}{0.7} \\
\nRW{} & $-21.3$\ci{-24.3}{-18.5} & $-2.4$\ci{-4.3}{-0.5} & $-12.7$\ci{-14.5}{-10.8} \\
\addlinespace[1pt]
\multicolumn{4}{@{}l}{\emph{4B}} \\
\nRule{} & $+3.0$\ci{1.6}{4.5} & $+5.2$\ci{3.6}{6.7} & $-0.3$\ci{-1.4}{0.9} \\
control & $-0.6$\ci{-1.8}{0.5} & $+1.7$\ci{0.5}{2.9} & $+0.7$\ci{-0.5}{1.8} \\
\addlinespace[1pt]
\multicolumn{4}{@{}l}{\emph{9B}} \\
\nRule{} & $-1.3$\ci{-2.4}{-0.3} & $+4.6$\ci{3.4}{6.0} & $+0.5$\ci{-0.7}{1.6} \\
control & $-1.2$\ci{-2.3}{-0.1} & $+1.0$\ci{-0.0}{2.2} & $-0.6$\ci{-1.6}{0.4} \\
\bottomrule
\end{tabular}}
\end{table}

\paragraph{Decoding and selection data}
\xref{Table~}{tab:decoding} separates the two changes that the greedy variant makes and tests the rule on other
selection data (\xref{\S}{sec:horizon:rule}). Removing the presence penalty at temperature 0.6 raises the base loop
share and the gain of \nRule{} ($+4.4$\ci{2.6}{6.3} and $+5.9$\ci{4.3}{7.5}\pp over the frozen gain at 4B and 9B),
and greedy decoding adds $+9.0$\ci{4.8}{13.5} and $+7.1$\ci{3.2}{11.1}\pp more; the gain rises with the base loop share.
From OlympiadBench base loops the rule selects L12H12, L4H11, L1H7, L8H9 at 2B
and L1H5, L22H4, L17H6, L20H13 at 4B, one head in common with the MATH-500 selection at each size.  Leaving out the problems that supplied the MATH-500 loops changes little (2B: $+14.2$\ci{11.8}{16.7}\pp), so the difference does not come from reusing items. On Minerva (272 problems of the evaluator's release; no edit or rule was selected on it) the 2B \nRule{} gains $6.8$\ci{4.0}{9.7}\pp more than its control and $+0.4$\ci{-1.7}{2.3}\pp under forcing; the 4B and 9B bases loop in about 2\% of samples and \nRule{} does not gain.
\begin{table}[h]
\caption{Decoding and selection data for \nRule{} on MATH-500. Top: base loop share and the gain of \nRule{} over the
base under the frozen protocol, at temperature 0.6 without the presence penalty (four samples per problem), and under
greedy decoding; the 9B rows use the 4B indices. Bottom: \nRule{} with its heads chosen from MATH-500 loops (as in the
paper) or from OlympiadBench loops (frozen-protocol runs; the 4B MATH-500 loops are greedy), and their difference. Points, 95\% CIs; each analysis draws its own bootstrap, so the interval of a gain that appears
twice (here and in \xref{Table~}{tab:rule}) can differ by up to 0.4 points.}\label{tab:decoding}
\centering\footnotesize
\setlength{\tabcolsep}{2.0pt}
\resizebox{\columnwidth}{!}{%
\begin{tabular}{@{}llll@{}}
\toprule
 & frozen & no penalty & greedy \\
\midrule
4B base loop share & 2.7\% & 23.0\% & 45.8\% \\
4B gain & $+0.5$\ci{-0.6}{1.4} & $+4.9$\ci{3.2}{6.5} & $+13.8$\ci{9.8}{18.2} \\
9B base loop share & 2.2\% & 16.6\% & 32.8\% \\
9B gain & $+1.3$\ci{0.5}{2.1} & $+7.1$\ci{5.6}{8.7} & $+14.2$\ci{10.4}{18.0} \\
\midrule
 & MATH-500 loops & Olympiad loops & difference \\
\midrule
2B gain (frozen) & $+14.4$\ci{12.1}{16.8} & $+9.4$\ci{7.3}{11.7} & $-5.0$\ci{-6.7}{-3.2} \\
4B gain (greedy) & $+13.8$\ci{9.6}{18.2} & $+7.8$\ci{3.2}{12.4} & $-6.0$\ci{-10.0}{-2.2} \\
\bottomrule
\end{tabular}}
\end{table}

\paragraph{Forced termination at equal token cost}
\xref{Table~}{tab:cost} asks whether an edit under forced termination beats what decoding alone gives the base for the
same number of tokens (\xref{\S}{sec:heldout}). The base is forced at four limits (4{,}096, 8{,}192, 16{,}384 and
32{,}768 tokens) and at a fifth, chosen per arm so that the base's mean tokens match the arm's; a last variant forces
the base at its first detected loop.  In point estimates, no limit lets the forced base reach the edited model's accuracy at 0.8B or 2B; at the same 32{,}768-token limit the 9B OlympiadBench gap is 0.5 points and not distinguishable from 0.
\begin{table}[h]
\caption{Forced termination at equal token cost. Tokens: mean generated tokens (thousands), arm and base forced at 32{,}768. Matched cost: arm minus the base forced earlier, at the limit where its mean tokens match the arm's. Loop-triggered: arm minus the base forced at its first detected loop (0.42 to 1.13 times the arm's tokens). Points, 95\% CIs;
$^{\ast}$~beyond 0 after a Bonferroni correction over 18 statements; $^{g}$~greedy decoding.}\label{tab:cost}
\centering\footnotesize
\setlength{\tabcolsep}{2.0pt}
\resizebox{\columnwidth}{!}{%
\begin{tabular}{@{}lllcll@{}}
\toprule
size & benchmark & arm & tokens & matched cost & loop-triggered \\
\midrule
0.8B & MATH-500 & \eHorizon{} & 22.3 / 33.5 & $+10.1$\ci{8.1}{12.3}$^{\ast}$ & $+10.1$\ci{8.2}{12.2}$^{\ast}$ \\
0.8B & MATH-500 & \nRule{} & 24.4 / 33.5 & $+6.9$\ci{5.0}{8.8}$^{\ast}$ & $+8.2$\ci{6.3}{10.2}$^{\ast}$ \\
2B & MATH-500 & \nTE{} & 12.2 / 17.8 & $+4.1$\ci{2.4}{5.9}$^{\ast}$ & $+2.6$\ci{1.1}{4.3}$^{\ast}$ \\
2B & MATH-500 & \nRule{} & 13.0 / 17.8 & $+3.1$\ci{1.6}{4.8}$^{\ast}$ & $+2.6$\ci{1.1}{4.1}$^{\ast}$ \\
4B & MATH-500$^{g}$ & \nRule{} & 11.1 / 18.4 & $-2.0$\ci{-3.8}{-0.4} & $-1.8$\ci{-3.8}{0.2} \\
9B & MATH-500$^{g}$ & \nRule{} & 7.5 / 15.4 & $+0.6$\ci{-0.6}{1.8} & $+0.4$\ci{-0.8}{1.8} \\
2B & Olympiad & \nRule{} & 23.2 / 27.4 & $+4.8$\ci{3.4}{6.3}$^{\ast}$ & $+5.5$\ci{4.0}{7.1}$^{\ast}$ \\
4B & Olympiad & \nRule{} & 15.6 / 18.2 & $+1.1$\ci{-0.1}{2.4} & $-0.1$\ci{-1.4}{1.0} \\
9B & Olympiad & \nRule{} & 14.7 / 17.2 & $+2.3$\ci{1.1}{3.6}$^{\ast}$ & $+0.7$\ci{-0.4}{1.9} \\
\bottomrule
\end{tabular}}
\end{table}

\paragraph{Inside a loop}
\xref{Figure~}{fig:local} shows the local probes of \xref{\S}{sec:mechanism:local}--\ref{sec:mechanism:parallel} on
the 2B model. Panel~(a): both interventions lower copy fidelity in short loops (by 0.18 to 0.35) and neither does detectably in long-loop
maintenance.  Panel~(c): the share of 512-token continuations that lock into a
cycle where a base loop (period below 256) is about to start is 0.48 in the base, 0.16 at $\div4096$ and 0.56 at $\div32$.

\begin{figure}[!ht]\centering\includegraphics[width=\columnwidth]{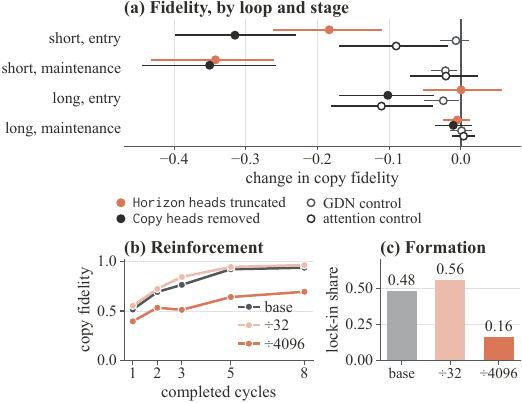}\caption{What the heads do inside a 2B loop (\xref{\S}{sec:mechanism:local},
\xref{\S}{sec:mechanism:reinforce}, \xref{\S}{sec:mechanism:parallel}). (a)~Change in copy fidelity. (b)~Fidelity
against completed cycles in short loops. (c)~Share of 512-token continuations that lock into a cycle.}\label{fig:local}\end{figure}

\end{document}